\documentclass[pdflatex,sn-mathphys-num]{sn-jnl}
\usepackage{lmodern}
\usepackage{graphicx,multirow}
\usepackage{amsmath,amssymb,amsfonts,mathrsfs}
\DeclareFontFamily{U}{rsfs}{\skewchar\font127 }
\DeclareFontShape{U}{rsfs}{m}{n}{<-6> rsfs5 <6-9> rsfs7 <9-> rsfs10}{}
\usepackage[table]{xcolor}
\usepackage{textcomp,booktabs,array,caption}
\usepackage{adjustbox,makecell,etoolbox}
\usepackage{float}
\usepackage{xurl}
\usepackage{pifont}

\renewenvironment{table}[1][tbp]{\tableorg[#1]}{\endtableorg}
\apptocmd{\thebibliography}{\interlinepenalty10000\relax\raggedright}{}{}
\newcommand{\tabnote}[1]{%
  \par\addvspace{3pt}%
  \begin{minipage}{\textwidth}\footnotesize #1\end{minipage}}%

\makeatletter
\renewcommand{\printabstract}{%
  \ifx\@abstract\empty\else
    \par{\leftskip=0pt\rightskip=0pt\parindent=0pt
    \noindent\begin{minipage}{\textwidth}\@abstract\end{minipage}\par}%
  \fi}
\makeatother

\hypersetup{bookmarksdepth=2,
  pdftitle={Risk Control Across Routing and Specialist Models in Medical AI},
  pdfauthor={Zhiyuan Wang, Binyu Tan, Yu Wang, Junyi Shen, Li Jiang, Xiaofeng Zhu, Kaidi Xu, Heng Tao Shen, Xiaoshuang Shi},
  pdfsubject={Preprint with Supplementary Information},
  pdfkeywords={medical AI, clinical routing, specialist models, risk control, selective prediction}
}

\ifdefined\pdfgentounicode
  \InputIfFileExists{glyphtounicode.tex}{}{}
\fi

\begin{document}
\pdfbookmark[0]{Main article}{mainarticle}

\title[Risk-controlled Medical AI]{Risk Control Across Routing and Specialist Models in Medical AI}

\author[1,5]{\fnm{Zhiyuan} \sur{Wang}}\email{yhzywang@gmail.com}
\equalcont{These authors contributed equally to this work.}

\author[1]{\fnm{Binyu} \sur{Tan}}\email{binyutan2024@gmail.com}
\equalcont{These authors contributed equally to this work.}

\author[2]{\fnm{Yu} \sur{Wang}}\email{Wangyu$\_$azj@outlook.com}
\equalcont{These authors contributed equally to this work.}

\author[3]{\fnm{Junyi} \sur{Shen}}\email{shenjunyi@scu.edu.cn}

\author[2]{\fnm{Li} \sur{Jiang}}\email{u0341992@yahoo.com}

\author[4]{\fnm{Xiaofeng} \sur{Zhu}}\email{seanzhuxf@gmail.com}

\author[5,6]{\fnm{Kaidi} \sur{Xu}}\email{kaidixu@cityu.edu.hk}

\author[7]{\fnm{Heng Tao} \sur{Shen}}\email{shenhengtao@tongji.edu.cn}

\author*[1]{\fnm{Xiaoshuang} \sur{Shi}}\email{xsshi2013@gmail.com}

\affil*[1]{
\orgdiv{School of Computer Science and Engineering},
\orgname{University of Electronic Science and Technology of China},
\orgaddress{
\street{No. 2006 Xiyuan Avenue, West Hi-Tech Zone},
\city{Chengdu},
\postcode{611731},
\state{Sichuan},
\country{China}}%
}

\affil[2]{
\orgdiv{Department of Laboratory Medicine},
\orgname{Sichuan Provincial People's Hospital},
\orgdiv{School of Medicine},
\orgname{University of Electronic Science and Technology of China},
\orgaddress{
\street{No. 32, West Second Section, First Ring Road},
\city{Chengdu},
\postcode{610072},
\state{Sichuan},
\country{China}}%
}

\affil[3]{
\orgdiv{Department of Liver Surgery},
\orgname{West China Hospital, Sichuan University},
\orgaddress{
\street{No. 37 Guoxue Alley},
\city{Chengdu},
\postcode{610041},
\state{Sichuan},
\country{China}}%
}

\affil[4]{
\orgdiv{School of Computer Science and Technology},
\orgname{Hainan University},
\orgaddress{
\street{No. 58 Renmin Avenue},
\city{Haikou},
\postcode{570228},
\state{Hainan},
\country{China}}%
}

\affil[5]{
\orgdiv{Department of Data Science},
\orgname{City University of Hong Kong},
\orgaddress{
\street{83 Tat Chee Avenue},
\city{Kowloon},
\state{Hong Kong SAR},
\country{China}}%
}

\affil[6]{
\orgdiv{Hong Kong Institute of AI for Science},
\orgname{City University of Hong Kong},
\orgaddress{
\street{83 Tat Chee Avenue},
\city{Kowloon},
\state{Hong Kong SAR},
\country{China}}%
}

\affil[7]{
\orgdiv{School of Computer Science and Technology},
\orgname{Tongji University},
\orgaddress{
\street{No. 4800 Cao'an Highway},
\city{Shanghai},
\postcode{201804},
\state{Shanghai},
\country{China}}%
}

\abstract{
Medical imaging workflows must select the right diagnostic pathway and decide which predictions to retain or refer for human review. Testing only correctly routed cases can miss the risk of accepting a plausible answer to the wrong task. Our two-stage framework links these decisions, calibrating specialist acceptance on router-assigned cases and counting accepted misroutes as errors. Retrospective, patient-disjoint, source-capped evaluation covered ten study-defined pathways from ten public imaging datasets across five modality groups. At exploratory routing and specialist accepted-error targets of 1\% and 20\%, accepted-case error was 17.0\%, model coverage 79.7\% and modeled referral 20.3\%. Compared with routed specialist-only rejection, accepted wrong-route contamination fell from 3.00\% to 0.49\%, with coverage 1.3 percentage points lower. Here we provide a foundation for predeployment evaluation of which decisions to retain under explicit risk criteria and whether unnecessary human review could be reduced.
}


\maketitle

Artificial intelligence (AI), including foundation models, is increasingly explored for medical imaging and decision support~\citep{teo2025generative,rao2025multimodal,mcduff2025towards,tu2025towards,saab2026advancing,liu2025generalist}. In a sequential imaging system, pathway assignment determines which task-specific specialist interprets an input~\citep{tao2026llm,kang2026large,xu2026dxdirector}. A wrong assignment can therefore change both the diagnostic task and the specialist's input population, even if each model performs well on its intended task. This creates an engineering problem beyond isolated predictive accuracy: deciding which outputs to retain and which to defer, while accounting for errors introduced by upstream selection. Strong average accuracy alone does not establish appropriate AI acceptance for an individual decision~\citep{chakraborti2025personalized,kim2026defining,bedi2025testing,bedi2026holistic}. A workflow-level acceptance policy should consequently evaluate the risk of the complete sequence alongside the fraction of decisions retained for AI assistance and deferred for human review~\citep{hager2024evaluation,ramaswamy2026chatgpt,shekar2025people,naturemedicine2025humanloop,lekadir2025future}.

Previous studies have sought to improve the reliability of AI through uncertainty
quantification, selective prediction, and abstention, allowing models to identify
outputs that warrant greater caution or deferral~\citep{chakraborti2025personalized,farquhar2024detecting,vazhentsev2026uncertainty,pmlr-v258-wang25i,wang2026coin}.
More recent risk-control approaches go beyond uncertainty ranking by calibrating
model acceptance against prespecified error or loss targets using held-out
data~\citep{kim2026defining,angelopoulos2024conformal,pmlr-v266-hulsman25a}.
In parallel, clinical AI is increasingly being investigated as part of multistage
workflows involving triage, specialty referral, diagnostic reasoning, and collaboration
between generalist and specialist models~\citep{tao2026llm,kang2026large,xu2026dxdirector,gaber2025evaluating,he2026towards,luo2026clinical}.
Although many selective and risk-controlled prediction methods focus on a single decision point~\citep{vazhentsev2026uncertainty,angelopoulos2024conformal,pmlr-v266-hulsman25a,wang2026coin,jia-etal-2026-balancerag},
linear expectation constraints (LEC) provide a general calibration mechanism, including two-model cascades and a multi-model routing formulation~\citep{wang2026lec}. 
In the cascade evaluated in that work, routing selects an alternative predictor for the same task. Here, pathway assignment is itself an error-bearing decision: an incorrect assignment changes the downstream task and the label space in which the specialist output is interpreted. 
Evaluations of multistage
clinical AI have otherwise primarily emphasized predictive
performance, workflow efficiency, or coordination between
components~\citep{tao2026llm,kang2026large,xu2026dxdirector,gaber2025evaluating,he2026towards,luo2026clinical}.
This distinction matters because sequential clinical decisions are not independent:
an upstream decision can alter both which downstream model is invoked and the
population that model subsequently encounters~\citep{luo2026clinical,li2026scaling}.
An incorrect routing decision may therefore expose a case to an inappropriate
specialist model, which can still generate a plausible output within the wrong
diagnostic context~\citep{li2026scaling}.
Reliability assessed independently at individual stages does not necessarily
characterize the risk or clinical utility of the complete workflow; indeed,
improvements to an isolated AI component do not necessarily translate into
improvements in the downstream clinical pathway~\citep{bedi2026holistic,luo2026clinical,woznitza2026ai}.
How to formulate and calibrate accepted-case risk after pathway selection therefore remains a practical question for sequential medical-imaging systems.

\begin{figure}[!t]
    \centering
    \includegraphics[width=\linewidth]{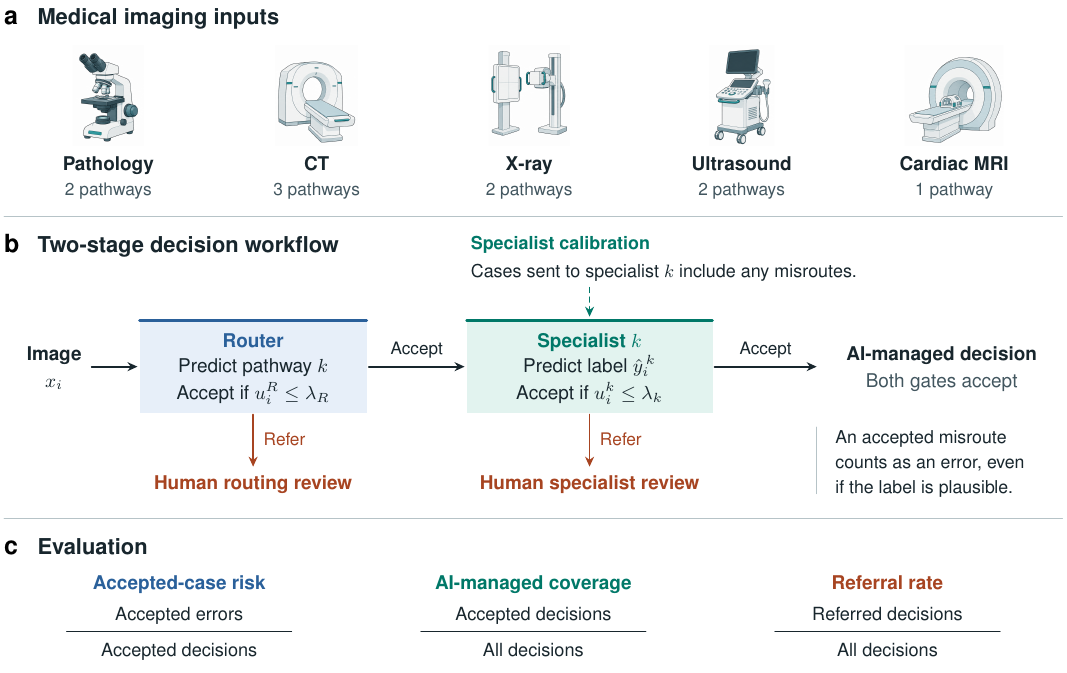}
    \caption{\textbf{Operational routing and specialist rejection for medical-imaging decisions.} \textbf{a}, Five input groups: pathology, computed tomography (CT), X-ray, ultrasound and cardiac magnetic resonance imaging (MRI); X-ray includes chest radiography and mammography. \textbf{b}, A router recommends a pathway and applies a calibrated acceptance gate. Accepted inputs reach the selected pathway-specific specialist, whose calibrated gate determines AI-managed output or specialist review; router rejection leads to routing review. The dashed calibration link emphasizes that specialist calibration retains misroutes in the operational routed streams. \textbf{c}, Evaluation distinguishes accepted-case risk, coverage and referral. Both gates must accept an AI-managed decision; acceptance is not an individual-patient safety guarantee. }
    \label{fig:overview}
\end{figure}

Here, we develop a routing-aware framework for risk-controlled clinical-imaging workflows, in which pathway assignment and specialist diagnosis are calibrated as distinct decisions, as illustrated in Fig.~\ref{fig:overview}.
The router selects among task-specific specialists with different label spaces; an accepted decision is correct only when both the pathway assignment and the specialist prediction are correct. We first calibrate and fix the router, then construct each specialist’s calibration population from the cases that the router actually accepts and assigns to that pathway. Misrouted cases remain in these populations and are counted as downstream errors. Applying the LEC calibration rule to these workflow-specific risk definitions yields separate routing and pathway acceptance criteria, while their composition links pathway-level risk to end-to-end accepted-case risk under the stated assumptions. Either stage can defer to human review, enabling a measurable trade-off between AI-managed coverage and referral.

The study makes three main contributions:
\begin{itemize}

\item \emph{Routing-aware risk formulation.}
We formulate pathway assignment and specialist diagnosis as distinct decisions with task-specific label spaces. Counting accepted misroutes as downstream errors connects pathway-specific risks to whole-workflow risk, rather than assessing specialists only on their intended populations.

\item \emph{Sequential routed-stream calibration.}
 We calibrate the router first and then calibrate each specialist on the accepted stream assigned to its predicted pathway using disjoint calibration data. 
 Separate routing and pathway risk targets accommodate upstream selection and pathway heterogeneity without removing misroutes.

\item \emph{Retrospective imaging-workflow evaluation.}
We retrospectively evaluate the framework across ten study-defined imaging pathways using patient-disjoint analysis; the dataset--pathway mapping is reported in Supplementary Table~\ref{tab:dataset_summary}.
We evaluate accepted-case risk together with AI-managed coverage, human referral,
routing-error propagation, and the calibration evidence available to individual
specialist pathways.

\end{itemize}

Across this heterogeneous setting, the proposed workflow retains substantial
AI-managed coverage, and all ten pathway accepted-error point estimates are below
the selected target. These point estimates do not establish simultaneous pathway
control. Shared-threshold calibration has a higher worst-pathway point estimate,
whereas oracle-clean calibration is only slightly above the target in one pathway.
Router and specialist rejection act at different decisions, and their combined
operating point depends on the available routed calibration evidence.
These findings support evaluating reliability within operational pathways and
across the complete workflow.\par
\section{Results}
\subsection{Experimental setup}
\label{sec:results_setup}
We evaluate a sequential workflow in which a router assigns each input to a study-defined diagnostic pathway and the selected specialist provides disease-specific decision support. Either stage can abstain. Specialists are calibrated on the operational streams produced by the router, including incorrectly routed observations; an accepted misroute counts as a downstream error. Reference pathways reflect dataset-defined tasks rather than observed clinician referrals.

The evaluation contains 129,834 dataset-defined decisions from 36,935 dataset-identified patients across ten public medical-imaging datasets and ten study-defined diagnostic pathways. Five modality groups comprise two pathology, three computed tomography (CT), two X-ray (chest-radiography and mammography), two ultrasound and one cardiac magnetic resonance imaging (MRI) pathway (Supplementary Tables~\ref{tab:dataset_summary} and~\ref{tab:split_counts}). Adapters are developed once using a patient-disjoint split of 35\% for training, 5\% for validation and 60\% for the downstream experiment. UniMed-CLIP routes inputs to specialists based on UNI, DINOv2-large, RAD-DINO, USFM or CineMA; all models, predictions and uncertainty scores are then frozen.

For each of \(B=500\) source-stratified repetitions, the downstream pool is sampled with a cap of 1,850 eligible patients per source. The resulting 5,529 patients are assigned without overlap to router calibration (1,659), specialist calibration (1,659) and held-out testing (2,211), corresponding to 30\%/30\%/40\%. Sampling does not use predictions, uncertainty scores or outcomes. We call this capped design source-balanced because it reduces the largest source's dominance; sources do not receive equal weights. The primary patient-balanced analysis samples one dataset-defined decision uniformly per included patient, giving patients equal weight without constructing an aggregated patient diagnosis. Sensitivity analyses retain all decisions with patient-clustered inference or restrict to patient- and volume-scoped labels (Methods).

The selected operating point uses router accepted-error target \(\beta=0.01\) and common specialist target \(\alpha=0.20\) for both calibration and reporting. Accepted-case error is the erroneous fraction among accepted decisions; AI-managed coverage is the fraction accepted by both stages. Referral is its complement, without an assumed human-review outcome. We report 95\% bootstrap percentile intervals from 1,000 source-dataset-stratified patient-cluster resampling replicates, with a fresh partition and recalibrated thresholds in each replicate. These intervals summarize joint partition and resampling variability for a single-split procedure; they do not provide confidence coverage for the point estimates pooled over 500 partitions (Methods).

\begin{figure}[!t]
\centering
\includegraphics[width=\linewidth]{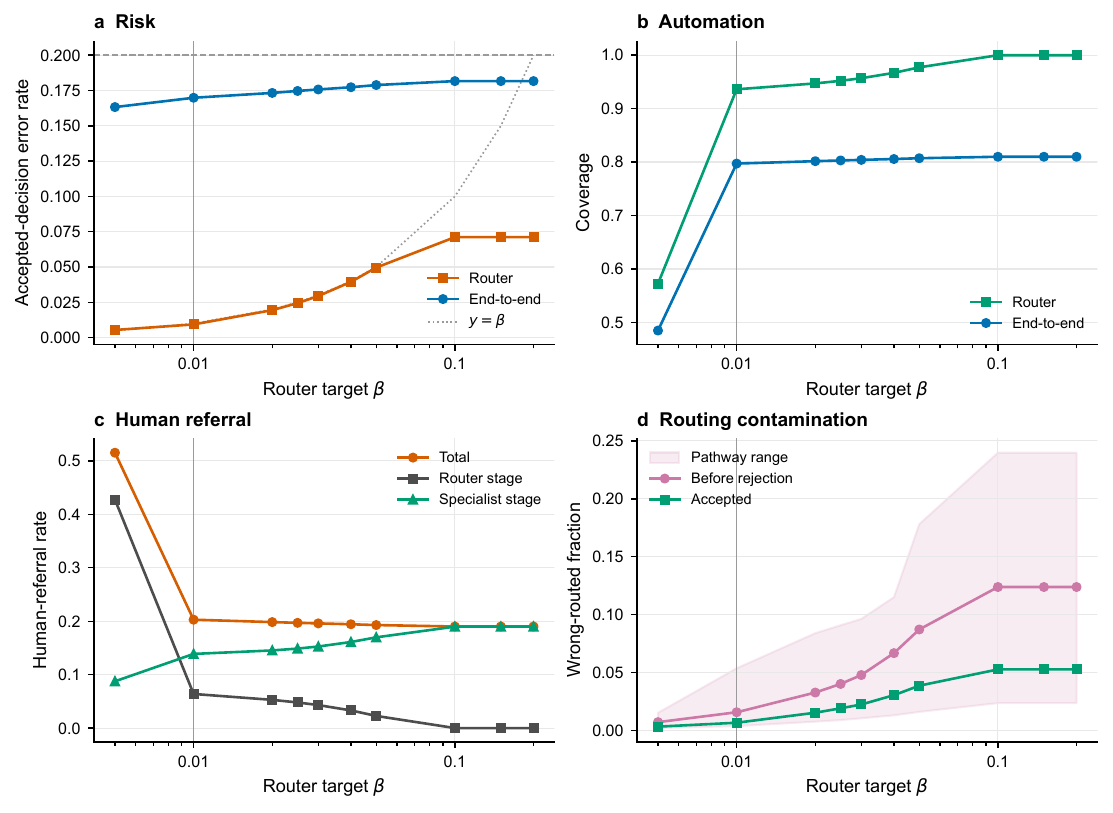}
\caption{\textbf{Router selectivity and downstream performance under source-balanced sampling.} Router and specialist thresholds are recalibrated across router targets at specialist target \(\alpha=0.20\). \textbf{a}, Router and end-to-end accepted-decision error; reference lines show router target equality and the specialist target. \textbf{b}, Router and end-to-end coverage. \textbf{c}, Total referral and the absolute contributions from the router and specialist stages. \textbf{d}, Pathway-averaged wrong-route fractions before specialist rejection and among accepted decisions; shading shows the pathway range. The vertical line marks the primary router target \(\beta=0.01\). Each source contributes at most 1,850 downstream patients before role assignment. Curves summarize the patient-disjoint analysis; shading is not a confidence band.}
\label{fig:beta_sensitivity}
\end{figure}

\subsection{Router rejection limits accepted routing contamination}
\label{sec:results_router}
We first ask how router rejection changes downstream performance. Varying \(\beta\) changes accepted pathway assignments and the streams on which specialists are recalibrated. At the primary point, proposed-workflow error is \(0.170\) (95\% bootstrap percentile interval, \(0.139\)--\(0.198\)) and coverage is \(0.797\) (\(0.681\)--\(0.824\)). Router error is \(0.009\) and router coverage is \(0.936\) (Fig.~\ref{fig:beta_sensitivity}a,b). Router calibration and all ten Proposed LEC specialist calibrations are feasible in every one of the 500 reference partitions; the router is also feasible in all 1,000 bootstrap replicates.

Router referral is \(0.064\), the additional specialist-stage referral contribution is \(0.139\), and total referral is \(0.203\) (Fig.~\ref{fig:beta_sensitivity}c). Conditional specialist coverage among router-accepted decisions is \(0.852\). As \(\beta\) becomes permissive, router coverage approaches one and the proposed workflow converges to routed specialist-only rejection. Over the same sweep, pathway-averaged wrong-route contamination increases before and after specialist rejection (Fig.~\ref{fig:beta_sensitivity}d). At \(\beta=0.01\), the upstream gate therefore reduces routing contamination while producing a modest point reduction in coverage relative to routed specialist-only rejection.

\subsection{Pathway-specific calibration and routed-stream heterogeneity}
\label{sec:results_pathway}
\begin{figure}[!t]
\centering
\includegraphics[width=\linewidth]{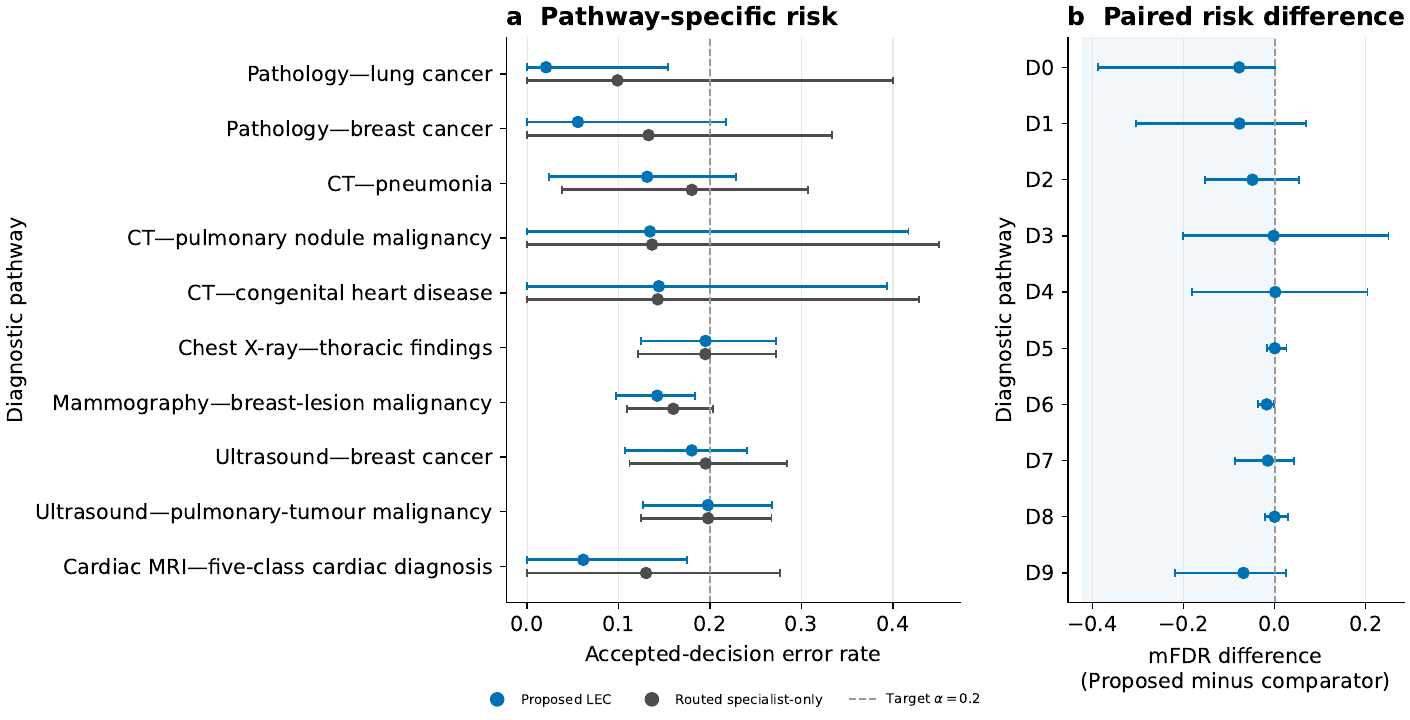}
\caption{\textbf{Pathway-specific risk and paired comparator differences under source-balanced sampling.} Primary analysis at \(\alpha=0.20\), \(\beta=0.01\) and \(B=500\) patient-disjoint partitions. \textbf{a}, Accepted-decision error for Proposed LEC and routed specialist-only rejection; the dashed line marks \(\alpha=0.20\). LEC denotes linear expectation constraints. The plot label mFDR abbreviates marginal false discovery rate and denotes the empirical accepted-case error statistic here. The intervals are method-specific 2.5th--97.5th bootstrap percentile intervals. \textbf{b}, Proposed-minus-routed-specialist-only accepted-case error differences with replicate-wise paired intervals; negative values indicate lower proposed-workflow error. D0--D9 follow Supplementary Table~\ref{tab:per_disease_risk}. Points pool the 500 reference partitions. Intervals summarize 1,000 recalibrated single-split bootstrap replicates with joint partition and patient-cluster resampling variability; they are not confidence intervals for the pooled point estimator. Valid paired-replicate counts are 988 for D0, 999 for D1, 994 for D3, 999 for D9 and 1,000 otherwise.}
\label{fig:per_disease_risk}
\end{figure}

Pooled performance can conceal pathway heterogeneity when stream sizes differ. All ten proposed-workflow pathway point estimates are below \(0.20\), ranging from \(0.021\) in lung-cancer pathology to \(0.198\) in pulmonary-tumour ultrasound (Fig.~\ref{fig:per_disease_risk}a; Supplementary Table~\ref{tab:per_disease_risk}); the pathway macro-average is \(0.126\). Predicted-pathway end-to-end retention ranges from \(0.687\) for pulmonary-nodule CT to \(0.976\) for mammography. Conditional specialist retention among router-accepted decisions ranges from \(0.741\) to \(0.998\). The former conditions on the predicted-pathway assignment and the latter additionally conditions on router acceptance; neither is a reference-pathway recall (Supplementary Methods, Section~\ref{sec:supp_metrics}).

The largest pathway point difference relative to routed specialist-only rejection occurs for lung-cancer pathology: \(-0.078\) (95\% bootstrap percentile interval, \(-0.389\) to \(0.000\); Fig.~\ref{fig:per_disease_risk}b). The mammography interval excludes zero, with a paired difference of \(-0.018\) (\(-0.037\) to \(-0.002\)); the other displayed pathway intervals include zero. Seven pathway risk intervals extend above \(0.20\). The ten point estimates below target therefore provide descriptive attainment at the pooled operating point, not simultaneous pathway-level confidence or evidence of superiority in every pathway.

\subsection{Calibration strategies and workflow-level trade-offs}
\label{sec:results_baselines}
We compare five alternatives using matched frozen scores, source-balanced patient partitions and held-out decisions (Table~\ref{tab:baselines}). Full automation has system risk \(0.337\), worst-pathway risk \(0.439\), and two pathway point estimates at or below \(0.20\). Router-only rejection retains coverage \(0.936\) but has system risk \(0.293\), worst-pathway risk \(0.405\), and six pathways meeting the target, showing that selective routing alone does not resolve downstream diagnostic errors.

\begin{table}[!t]
\centering
\caption{\textbf{Patient-clustered comparison of the proposed workflow and baseline strategies.} All methods use the same patient-disjoint partitions with specialist accepted-error target $\alpha=0.20$ and router target $\beta=0.01$. LEC, linear expectation constraints; mFDR, marginal false discovery rate (accepted-case risk). Source-balanced patient sampling was applied before calibration/test role assignment. Routed specialist-only retains every router assignment and applies pathway-specific specialist calibration to the resulting unfiltered routed streams; Proposed LEC additionally applies calibrated router abstention. Wrong-route fractions therefore remain defined for both methods. Entries are pooled estimates over the 500 partitions. Each displayed interval is a 2.5th--97.5th bootstrap percentile interval from 1,000 recalibrated single-split replicates with joint partition and source/role-stratified patient resampling variability; it is not a confidence interval for the pooled estimator.}
\label{tab:baselines}
\begin{adjustbox}{max width=\textwidth,center}
\small
\setlength{\tabcolsep}{3pt}
\renewcommand{\arraystretch}{1.12}
\begin{tabular}{lccccc}
\toprule
Method & \makecell{System mFDR\\(95\% interval)} & \makecell{Coverage\\(95\% interval)} & \makecell{Worst-pathway\\mFDR} & \makecell{Pathways\\$\leq\alpha$} & \makecell{Accepted\\wrong-route\\fraction} \\
\midrule
Full automation & \makecell{0.337\\{[0.313, 0.364]}} & \makecell{1.000\\{[1.000, 1.000]}} & 0.439 & 2/10 & 0.071 \\
Router-only rejection & \makecell{0.293\\{[0.269, 0.319]}} & \makecell{0.936\\{[0.818, 0.952]}} & 0.405 & 6/10 & 0.009 \\
Routed specialist-only & \makecell{0.182\\{[0.149, 0.212]}} & \makecell{0.810\\{[0.778, 0.837]}} & 0.198 & 10/10 & 0.030 \\
Shared threshold & \makecell{0.199\\{[0.167, 0.235]}} & \makecell{0.826\\{[0.724, 0.860]}} & 0.303 & 8/10 & 0.002 \\
Oracle-clean calibration & \makecell{0.175\\{[0.142, 0.206]}} & \makecell{0.802\\{[0.717, 0.821]}} & 0.201 & 9/10 & 0.005 \\
Proposed LEC & \makecell{0.170\\{[0.139, 0.198]}} & \makecell{0.797\\{[0.681, 0.824]}} & 0.198 & 10/10 & 0.005 \\
\bottomrule
\end{tabular}
\end{adjustbox}
\end{table}

The calibrated downstream alternatives differ primarily in pathway reliability and routing contamination. Shared-threshold calibration has system risk \(0.199\), coverage \(0.826\), worst-pathway risk \(0.303\), and eight pathways meeting the target. Oracle-clean calibration has system risk \(0.175\) (95\% bootstrap percentile interval, \(0.142\)--\(0.206\)), coverage \(0.802\) (95\% bootstrap percentile interval, \(0.717\)--\(0.821\)), worst-pathway risk \(0.201\), and nine pathways meeting the target. Routed specialist-only rejection has risk \(0.182\), coverage \(0.810\), worst-pathway risk \(0.198\), and ten pathways meeting the target. Proposed LEC has risk \(0.170\), coverage \(0.797\), worst-pathway risk \(0.198\), and ten pathways meeting the target. Relative to routed specialist-only rejection, the proposed gate has point differences of approximately \(-1.2\) percentage points in accepted-case error and \(-1.3\) percentage points in coverage; inference requires the paired intervals below.

\begin{figure}[!t]
\centering
\includegraphics[width=\linewidth]{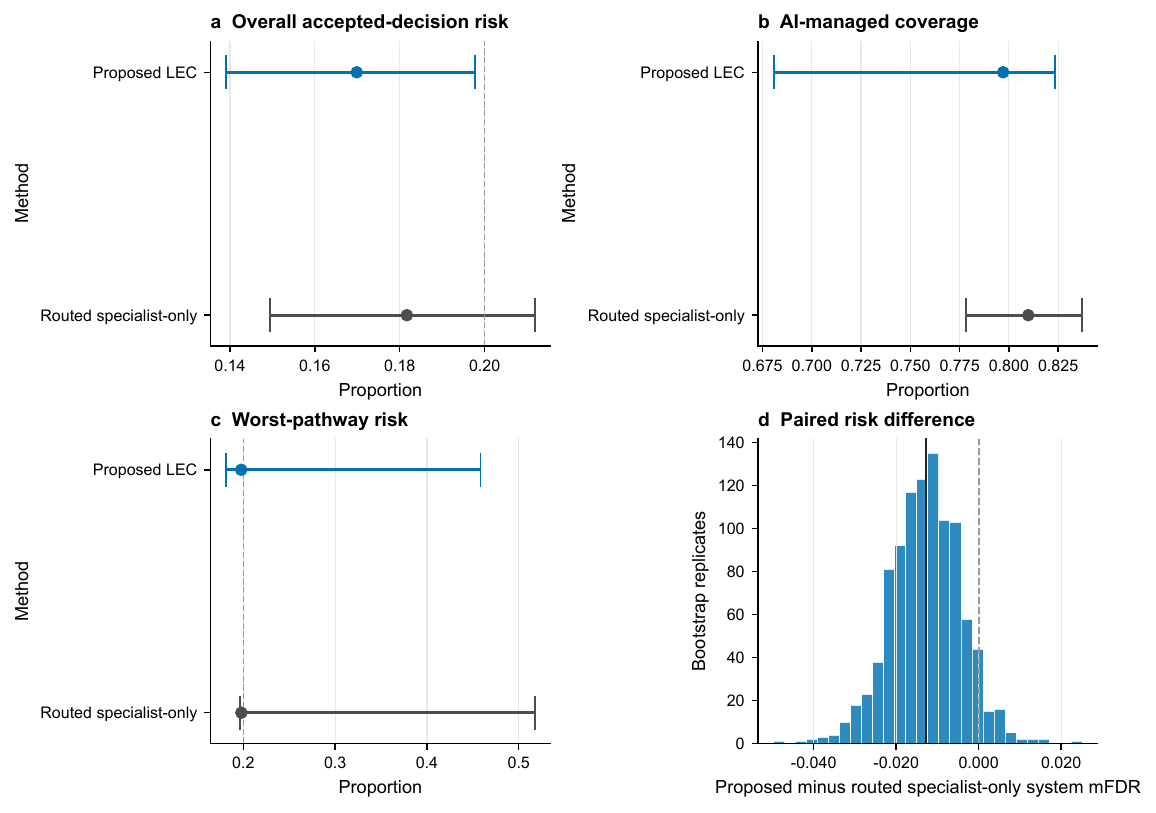}
\caption{\textbf{Patient-cluster bootstrap comparison with routed specialist-only rejection under source-balanced sampling.} Primary analysis at \(\alpha=0.20\) and \(\beta=0.01\). \textbf{a}, Overall accepted-decision risk. \textbf{b}, AI-managed coverage. \textbf{c}, Worst-pathway risk. Points pool the 500 reference partitions. Intervals in a--c are method-specific 2.5th--97.5th bootstrap percentile intervals from 1,000 recalibrated single-split replicates, reflecting joint partition and source/role-stratified patient resampling variability. They are not confidence intervals for the pooled estimator. \textbf{d}, Replicate-wise paired bootstrap distribution of the accepted-case error difference (Proposed LEC minus routed specialist-only); negative values indicate lower proposed-workflow error. The plot labels this quantity as marginal false discovery rate (mFDR). LEC denotes linear expectation constraints. Calibration is repeated within every bootstrap replicate; infeasible calibrations invoke reject-all and contribute zero coverage.}
\label{fig:bootstrap}
\end{figure}

Method-specific bootstrap percentile intervals for overall error, coverage and worst-pathway risk are shown in Fig.~\ref{fig:bootstrap}a--c. The replicate-wise paired system-risk distribution in Fig.~\ref{fig:bootstrap}d gives a risk difference of \(-0.0118\) (95\% bootstrap percentile interval, \(-0.0303\) to \(0.0041\)); the paired coverage difference is \(-0.0128\) (\(-0.1162\) to \(0.0023\)). The worst-pathway point difference is effectively zero, with a wide interval (\(-0.202\) to \(0.145\)). These intervals establish neither superiority nor equivalence in overall error, coverage or worst-pathway risk. By contrast, accepted wrong-route contamination is \(0.0049\) for Proposed LEC and \(0.0300\) for routed specialist-only rejection; the paired difference is \(-0.0250\) (\(-0.0398\) to \(-0.0137\)). The supported incremental contribution of the calibrated router gate is therefore reduced accepted routing contamination with a modest point reduction in coverage.

\subsection{Pathway-dependent contributions of routing errors}
\label{sec:results_contamination}
\begin{figure}[!t]
\centering
\includegraphics[width=\linewidth]{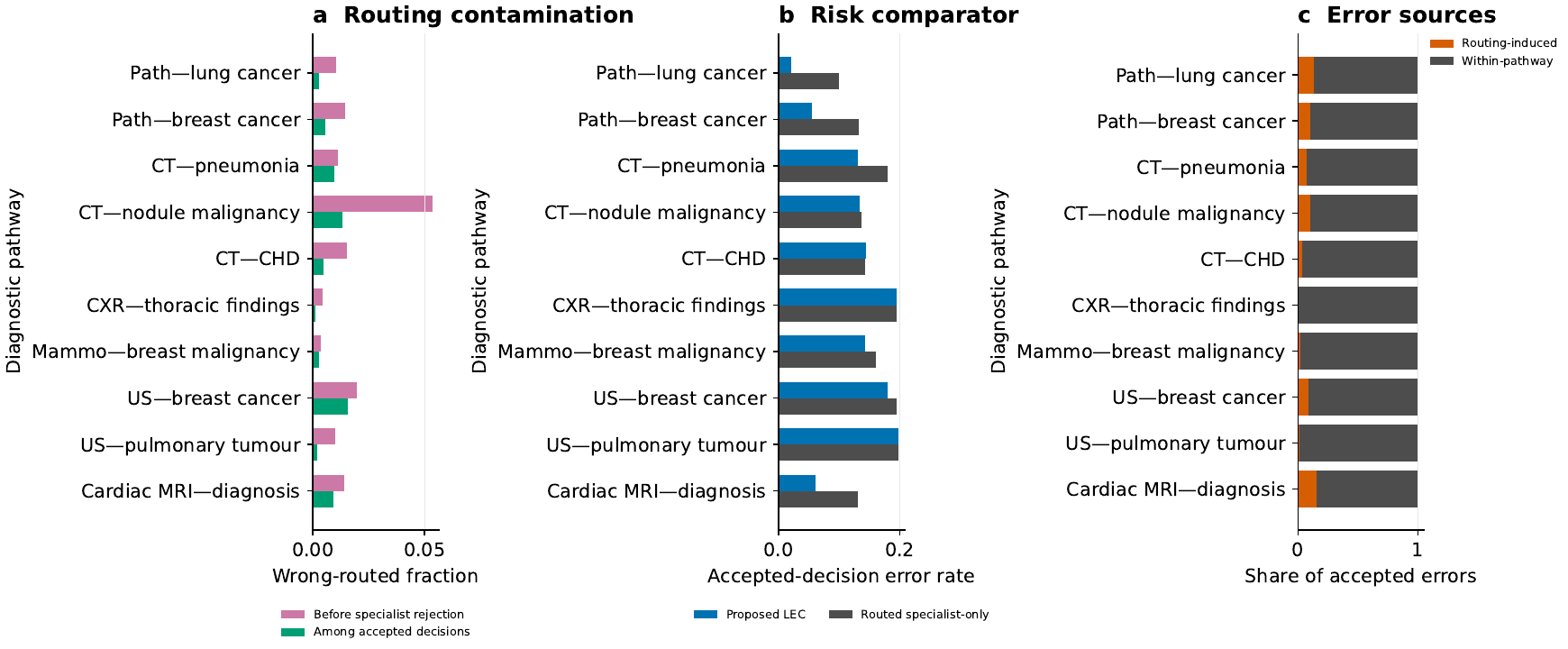}
\caption{\textbf{Routing contamination, comparator risk and accepted-error sources under source-balanced sampling.} Primary analysis at \(\alpha=0.20\) and \(\beta=0.01\). \textbf{a}, Wrong-route fractions before specialist rejection and among accepted decisions. \textbf{b}, Pathway accepted-decision error for Proposed LEC and routed specialist-only rejection. \textbf{c}, Accepted-error shares attributable to routing-induced and within-pathway diagnostic errors, summing to one for each pathway. Bars are pooled descriptive estimates without uncertainty intervals. Path, pathology; CHD, congenital heart disease; Mammo, mammography; US, ultrasound.}
\label{fig:contamination}
\end{figure}

We next examine which pathways retain routing errors after specialist rejection. The effect of specialist rejection on misroutes differs across pathways. In lung-cancer pathology, wrong-route contamination falls from \(0.010\) in the router-accepted stream to \(0.003\) among final accepted decisions, with \(75.8\%\) of wrong-routed decisions referred. In congenital-heart-disease CT, contamination falls from \(0.015\) to \(0.005\), with \(74.6\%\) of wrong-routed decisions referred (Fig.~\ref{fig:contamination}a). Chest radiography has low wrong-route contamination at both stages, whereas small routed streams show larger pathway-specific fractions.

Proposed and routed specialist-only pathway risks are generally close, with the largest point separation in lung-cancer pathology (Fig.~\ref{fig:contamination}b). Routing-induced errors constitute \(12.9\%\) of accepted errors in lung-cancer pathology, \(10.0\%\) in breast-cancer pathology and \(15.3\%\) in cardiac MRI (Fig.~\ref{fig:contamination}c; Supplementary Table~\ref{tab:contamination}). These results explain why misroutes must remain in downstream calibration and error accounting even when pooled contamination is low.

Calibration evidence, target sensitivity, comparability diagnostics and illustrative utility differences are reported in Supplementary Results, Sections~\ref{sec:supp_results_comparators}--\ref{sec:supp_results_utility}.
\section{Discussion}
The capped, patient-balanced analysis reports accepted-case error of \(0.170\), AI-managed coverage of \(0.797\), and all ten pathway point estimates below the \(0.20\) target. The calibrated router gate reduces accepted wrong-route contamination from \(0.0300\) to \(0.0049\) relative to routed specialist-only rejection; the paired 95\% bootstrap percentile interval for the difference, \(-0.0398\) to \(-0.0137\), excludes zero. This finding supports routing-error containment, with a 1.3-percentage-point reduction in coverage at the selected operating point. Paired intervals include zero for differences in overall error, coverage and worst-pathway risk, establishing neither superiority nor equivalence on these outcomes. The findings complement selective prediction and risk-controlled medical AI~\citep{angelopoulos2024conformal,pmlr-v266-hulsman25a} and workflow-level evaluation~\citep{hager2024evaluation,bedi2026holistic,luo2026clinical} by identifying the operational population on which reliability is assessed.

The engineering contribution is a routing-aware risk formulation and sequential calibration protocol for clinical-imaging workflows, linking upstream task selection to downstream acceptance decisions. The LEC calibration rule is retained~\citep{wang2026lec}, but the objects it calibrates are specified jointly with the workflow: pathway assignment, specialist prediction and errors arising from their composition. Calibrating specialists on the router-induced streams keeps misroutes within the relevant error budgets and links pathway-specific acceptance to whole-workflow risk and referral. 
Shared thresholds obscure pathway heterogeneity, whereas oracle-clean calibration excludes operational misroutes and leaves one pathway slightly above target (worst-pathway error, \(0.201\)). Full automation and router-only rejection have larger accepted-error point estimates, supporting the use of specialist rejection in this setting. Proposed and routed specialist-only workflows both calibrate specialists on operational inputs; the proposed workflow additionally calibrates acceptance of the router's assignment. The two gates therefore address distinct decisions, even when their pooled performance is similar.

The intended practical value is an auditable AI-retention and human-review deferral policy within an explicitly evaluated risk--coverage trade-off. Coverage measures decisions retained for AI support; referral identifies decisions requiring human review, rather than measured workload savings or correct human diagnoses. Calibration evidence limits this trade-off: full-allocation reference partitions are feasible, but some pathway calibrations become infeasible under bootstrap resampling or reduced calibration sizes. Seven pathway risk intervals extend above \(0.20\), particularly in small routed streams. Marginal risk control under the stated assumptions does not imply simultaneous confidence across pathways or individual-patient safety. Clinical risk targets and calibration-evidence requirements would need to reflect the task, review capacity and consequences of accepted errors; the benchmark's \(0.20\) target and source cap are exploratory choices.

This retrospective study constructs pathways from existing imaging datasets rather than observed clinical referrals. Sampling one dataset-defined decision per patient gives patients equal weight but does not aggregate all images, lesions or nodules into a patient diagnosis. Capping large sources changes the target mixture without equalizing sources or representing clinical prevalence. Dataset-provided, source-prefixed identifiers maintain disjoint roles but do not independently exclude biological overlap between separately released datasets or overlap with foundation-model pretraining data. The public RAD-DINO checkpoint was pretrained on NIH-CXR, which overlaps the ChestX-ray14 source evaluated here. Patient-disjoint adapter development, calibration and testing therefore prevent downstream patient leakage but do not establish independence from foundation-model pretraining; the chest-radiography results should be interpreted as downstream adaptation and calibration of an in-domain pretrained encoder rather than external foundation-model generalization. The bootstrap intervals summarize joint partition and resampling variability of recalibrated single-split procedures, rather than confidence intervals for the pooled 500-partition estimator. Repeated partitions and bootstrap draws are not independent cohorts and do not establish exchangeability. Formal risk statements remain conditional on the implemented LEC rule and the unit entering each calibration loss. Transportability across hospitals, time, acquisition protocols and populations remains unknown, and human-review accuracy, efficiency and patient outcomes are unmeasured.

Future work should evaluate the framework in prospective, multicentre studies involving real clinical referral pathways and independent patient cohorts, with models, calibration protocols and operating points fixed before evaluation. 
Such studies should assess reliability under institutional and temporal distribution shifts, establish clinically appropriate risk targets, and examine how selective AI assistance affects clinician decisions, review workload, downstream management and patient outcomes. These evaluations are necessary to determine whether the proposed risk-controlled workflow translates into reliable and practically useful clinical decision support.
\section{Methods}

\subsection{Study design and construction of clinical pathways}
\label{sec:study_design}

\begin{figure}[!t]
    \centering
    \includegraphics[width=\linewidth]{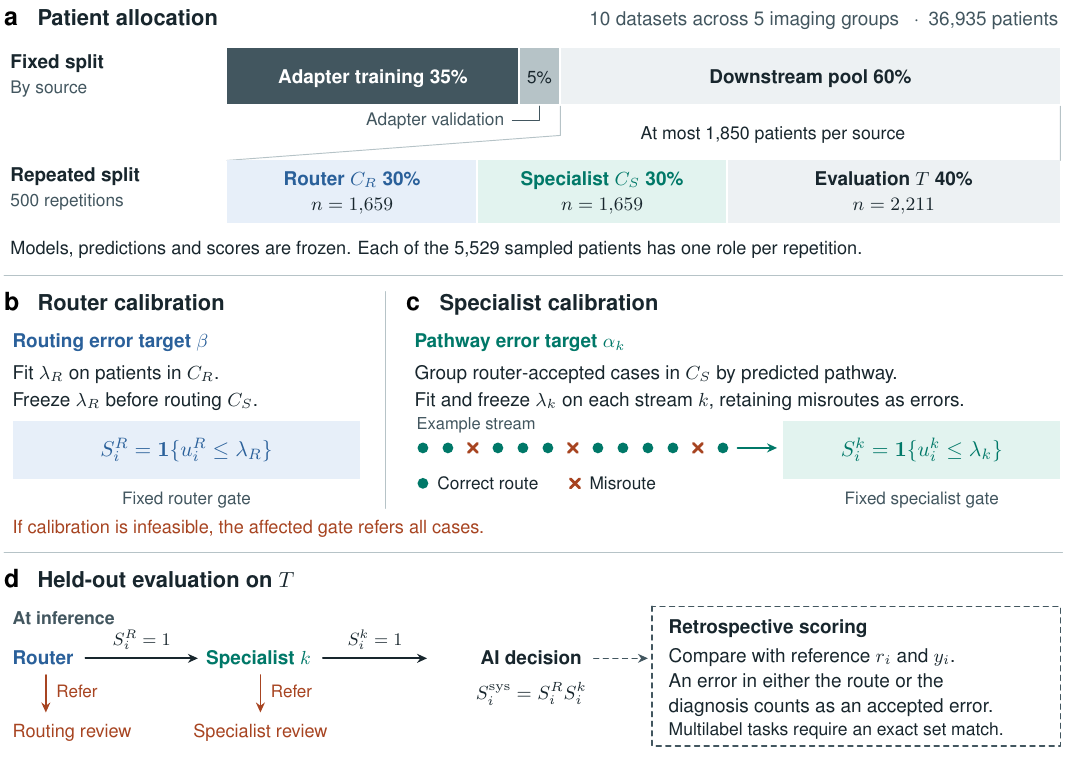}
    \caption{\textbf{Development, sequential calibration and evaluation of the two-stage workflow.} \textbf{a}, Ten datasets define ten pathways across five modality groups. Adapter development is separate from downstream analysis using frozen models, predictions and scores. Within each repetition, patients occupy disjoint router-calibration \(C_R\), specialist-calibration \(C_S\) and evaluation \(T\) roles (30\%/30\%/40\%). \textbf{b}, Calibrate router threshold \(\lambda_R\) on \(C_R\) at accepted-error target \(\beta\), then freeze it. \textbf{c}, Apply the fixed router and gate to \(C_S\), retaining misroutes in each predicted pathway \(k\); calibrate and freeze specialist threshold \(\lambda_k\) at target \(\alpha_k\). Infeasible calibration invokes universal referral at the affected gate, not zero error. \textbf{d}, Runtime router acceptance \(S^R\) and specialist acceptance \(S^k\) depend only on model outputs, uncertainty scores \(u\) and calibrated thresholds; both gates must accept. Dashed retrospective evaluation uses reference pathway \(r_i\) and label \(y_i\): correct routing and specialist prediction are both required, with exact label-set agreement for multilabel tasks. An accepted misroute or diagnostic error counts as an accepted error. Guarantees depend on the calibration and sampling assumptions.}
    \label{fig:method_overview}
\end{figure}

We retrospectively evaluate a two-stage workflow for clinical routing and pathway-specific specialist decision support (Fig.~\ref{fig:method_overview}). Ten datasets define ten pathways across pathology, CT, X-ray, ultrasound and cardiac MRI; X-ray comprises chest radiography and mammography. The frozen inference exports contain 129,834 dataset-defined decisions from 36,935 patients. Dataset-provided patient identifiers, prefixed by source, define the grouping unit. A reference pathway identifies the source dataset's modality and task, rather than an observed clinical referral. Task definitions, decision scopes, class distributions and preprocessing are given in Supplementary Methods, Section~\ref{sec:supp_datasets}, and Supplementary Table~\ref{tab:dataset_summary}.

We write a dataset-defined decision as \((x_i,r_i,y_i)\), where \(x_i\) is the input, \(r_i\in\{1,\ldots,K\}\) the reference pathway, and \(y_i\in\mathcal Y_{r_i}\) its task-specific label. Specialist label spaces \(\mathcal Y_k\) need not coincide.

A one-time, source-stratified patient split assigns 35\% to adapter training, 5\% to validation and 60\% to a downstream pool. Training optimizes adapter parameters; validation determines early stopping and checkpoint selection. These patients never enter downstream calibration or evaluation. All records follow their patient. After model selection, the models and inference outputs are frozen. Supplementary Table~\ref{tab:split_counts} reports this fixed development allocation and a reference downstream subdivision before source capping.

For each of \(B=500\) repetitions, we sample up to 1,850 eligible downstream patients without replacement per source, retaining smaller strata in full. Sampling uses the experiment seed and ignores predictions, uncertainty scores and outcomes. The resulting 5,529 patients are source-stratified into mutually exclusive router calibration \(C_R\), specialist calibration \(C_S\) and held-out evaluation \(T\), with fixed totals of 1,659, 1,659 and 2,211 (30\%/30\%/40\%). Before source capping, these proportions correspond nominally to 18\%/18\%/24\% of the complete cohort. A downstream patient can change role between repetitions but occupies only one role within each repetition.

The primary analysis uniformly samples one genuine dataset-defined decision per patient after role assignment, so decision and patient counts coincide. We denote the resulting sets by \(C_R=\{(x_i^R,r_i^R,y_i^R)\}_{i=1}^{n_{\mathrm{cal}}^R}\), \(C_S=\{(x_i^S,r_i^S,y_i^S)\}_{i=1}^{n_{\mathrm{cal}}^S}\) and \(T=\{(x_j^T,r_j^T,y_j^T)\}_{j=1}^{n_{\mathrm{test}}}\). Source capping reduces the largest source's contribution without equalizing source weights. For record-scoped labels, the target is a randomly sampled decision per patient, not an aggregated patient diagnosis. Thresholds are fitted sequentially on \(C_R\) and \(C_S\) and fixed before evaluation on \(T\).

\subsection{AI models and uncertainty estimation}
\label{sec:models_uncertainty}

UniMed-CLIP assigns each input to one of \(K=10\) fixed pathway descriptions using image--text similarity, without task-specific fine-tuning. Specialists comprise frozen encoders and trainable classification adapters: UNI for pathology, DINOv2-large for CT, RAD-DINO for chest radiography and mammography, USFM for ultrasound, and CineMA for cardiac MRI. Model sources, pathway prompts, preprocessing, adapter architecture and optimization are detailed in Supplementary Methods, Section~\ref{sec:supp_models}.

Only the adapters are optimized on the fixed development split. For ImageCHD and ChestX\_ray14, per-label classification thresholds convert sigmoid probabilities into predicted label sets. Each threshold is selected once on adapter-validation patients by maximizing per-label F1 over \(0.10,0.15,\ldots,0.90\) and stored with the adapter checkpoint. Downstream \(C_S\) fits uncertainty-acceptance thresholds, not these classification thresholds. Correctness in both multilabel tasks requires exact agreement between predicted and reference label sets.

For decision \(i\), the router yields \((\hat r_i,u_i^R)\), a predicted pathway and scalar uncertainty; specialist \(k\) yields prediction \(\hat y_i^k\in\mathcal Y_k\) and uncertainty \(u_i^k\). The calibration layer reads the frozen \texttt{router\_uncertainty} and specialist \texttt{uncertainty} fields without reconstructing probabilities or altering predictions. Router probabilities are softmax-transformed cosine similarities multiplied by the checkpoint's learned logit scale, capped at 100. The router and multiclass specialists use Shannon entropy; the multilabel specialists use summed Bernoulli entropies over sigmoid probabilities. No additional post-hoc temperature scaling is fitted. Larger scores indicate greater uncertainty. Each model is calibrated on its own score distribution; scores need not be comparable across models.

\subsection{Risk-controlled two-stage clinical AI workflow}

Both the router and the specialist use uncertainty-based acceptance rules.
Let \(\lambda_R\) denote the calibrated uncertainty threshold of the router and
\(\lambda_k\) the threshold of specialist \(k\), for \(k=1,\ldots,K\).

For decision \(i\), the router first produces a predicted pathway
\(\hat r_i\) and predictive-entropy score \(u_i^R\).
The router acceptance indicator is
\begin{equation}
S_i^R(\lambda_R)
=
\mathbf{1}\{u_i^R\leq\lambda_R\}.
\label{eq:router_acceptance}
\end{equation}
Here \(\mathbf{1}\{\cdot\}\) denotes an indicator.
If \(S_i^R(\lambda_R)=0\), the AI-generated routing decision is rejected and the
sample is referred for human review.
If \(S_i^R(\lambda_R)=1\), the routing decision is accepted and the sample is
forwarded to the predicted pathway \(k_i=\hat r_i\).

The selected specialist \(k_i\) then produces a disease-specific prediction
\(\hat y_i^{k_i}\) together with uncertainty score \(u_i^{k_i}\).
Its acceptance indicator is
\[
S_i^{k_i}(\lambda_{k_i})
=
\mathbf{1}\{u_i^{k_i}\leq\lambda_{k_i}\}.
\]
If \(S_i^{k_i}(\lambda_{k_i})=0\), the specialist output is rejected and the
sample is referred for human specialist review.
Otherwise, the specialist output is retained as an AI-assisted preliminary
decision.

A sample is considered AI-managed only when both stages accept their respective
outputs.
The end-to-end acceptance indicator is therefore
\begin{equation}
S_i^{\mathrm{sys}}
=
S_i^R(\lambda_R)\,
S_i^{k_i}(\lambda_{k_i}),
\qquad k_i=\hat r_i.
\label{eq:system_acceptance}
\end{equation}
Thus, \(S_i^{\mathrm{sys}}=1\) denotes an AI-managed decision, whereas
\(S_i^{\mathrm{sys}}=0\) denotes referral at either stage.

The two stages are governed by distinct risk targets.
The router target \(\beta\) controls the accepted-case error associated with
pathway assignment, whereas the specialist target \(\alpha_k\) controls the
accepted-case error within the routed stream received by specialist \(k\).
In the main evaluation, a common specialist target \(\alpha_k=\alpha\) is used
across all pathways while retaining a separately calibrated threshold for each
specialist.

Referral denotes abstention, without an assumed correct human outcome. The reported risk concerns AI-managed preliminary decisions; human-review accuracy, delay, resource use and subsequent clinical outcomes are not modelled.

\subsection{Operational routed-stream calibration}

Specialist calibration is performed on the operational routed streams induced by the
calibrated router rather than on oracle-clean subsets defined by the reference pathway
labels.
The router threshold \(\lambda_R\) is first calibrated using \(C_R\) and then fixed
before any specialist threshold is determined.
The same fixed router is subsequently applied to the disjoint specialist
calibration set \(C_S\), thereby reconstructing the operational input stream received
by each downstream specialist.

For a generic sample collection
\(\mathcal A=\{(x_i,r_i,y_i):i\in J_{\mathcal A}\}\), where \(J_{\mathcal A}\)
denotes its index set, the routed index set for specialist \(k\) is
\[
I_k^{\mathrm{route}}(\mathcal A;\lambda_R)
=
\left\{
i\in J_{\mathcal A}:
S_i^R(\lambda_R)=1,\,
\hat r_i=k
\right\}.
\]
The corresponding routed stream is
\begin{equation}
D_k^{\mathrm{route}}(\mathcal A;\lambda_R)
=
\left\{
(x_i,r_i,y_i):
i\in I_k^{\mathrm{route}}(\mathcal A;\lambda_R)
\right\}.
\label{eq:routed_stream}
\end{equation}
We apply Eq.~\eqref{eq:routed_stream} to \(C_S\) to construct the pathway-specific
specialist calibration streams and to the held-out test set \(T\) to construct the
corresponding routed evaluation streams.

The stream \(D_k^{\mathrm{route}}\) contains correctly routed decisions (\(r_i=k\)) and misroutes (\(r_i\neq k\)). Both are part of the operational specialist population. Removing misroutes using reference labels would create a calibration population that differs from the specialist's evaluation inputs.

We define router correctness and error indicators as
\[
A_i^R
=
\mathbf{1}\{\hat r_i=r_i\},
\]
and
\[
E_i^R
=
1-A_i^R
=
\mathbf{1}\{\hat r_i\neq r_i\}.
\]
For a decision \(i\in I_k^{\mathrm{route}}\), the downstream error indicator is
\begin{equation}
E_i^k
=
\mathbf{1}\{r_i\neq k\}
+
\mathbf{1}\{r_i=k,\hat y_i^k\neq y_i\}.
\label{eq:specialist_error}
\end{equation}
The two terms in Eq.~\eqref{eq:specialist_error} are mutually exclusive.
The first represents a routing-induced pathway error, whereas the second represents
a disease-classification error after correct routing.
Equivalently, specialist correctness is
\[
A_i^k
=
1-E_i^k
=
\mathbf{1}\{r_i=k,\hat y_i^k=y_i\}.
\]

The definition in Eq.~\eqref{eq:specialist_error} treats an incorrectly routed sample
as erroneous if it is subsequently accepted by the selected specialist, irrespective
of whether that specialist produces a plausible prediction within its own label space.
If the specialist rejects the sample, the routing error does not become an
AI-managed downstream decision and the sample is instead referred for human review.
Thus, upstream routing errors are neither removed during specialist calibration nor
ignored during end-to-end evaluation.

For each pathway \(k\), the uncertainty scores \(u_i^k\) and correctness indicators
\(A_i^k\) from
\(D_k^{\mathrm{route}}(C_S;\lambda_R)\) are used to calibrate the
pathway-specific specialist threshold \(\lambda_k\).
The resulting procedure therefore follows the sequential order
\[
C_R
\longrightarrow
\lambda_R
\longrightarrow
D_1^{\mathrm{route}}(C_S;\lambda_R),\ldots,
D_K^{\mathrm{route}}(C_S;\lambda_R)
\longrightarrow
\lambda_1,\ldots,\lambda_K.
\]
This calibration order makes the specialist calibration problems depend on the
calibrated router: changing the router operating point can
alter the size, composition and routing-error rate of every downstream calibration
stream.
The accepted-case risk targets and the procedure used to calibrate
\(\lambda_R\) and \(\lambda_k\) are defined in the following subsection.

\subsection{Accepted-case risk control and validity}

The objective of the framework is to control the error rate among decisions accepted
by the AI system rather than the average error rate over all samples.
For a generic acceptance indicator \(S(\lambda)\) and error indicator \(E\), the
accepted-case risk is
\begin{equation}
\Pr(E=1\mid S(\lambda)=1)
=
\frac{\mathbb{E}[S(\lambda)E]}
{\mathbb{E}[S(\lambda)]},
\label{eq:accepted_case_risk}
\end{equation}
whenever \(\mathbb{E}[S(\lambda)]>0\). For calibrated random thresholds, expectations and probabilities include calibration-sample randomness as well as the future decision; the notation does not assert conditional validity for every realized threshold.
We refer to the quantity in Eq.~\eqref{eq:accepted_case_risk} as the marginal false
discovery rate (mFDR).

Here \(n+1\) indexes a future observation after calibration on \(n\) observations at the relevant decision point. For the router, the accepted-case risk is
\begin{equation}
\mathrm{mFDR}_R(\lambda_R)
=
\Pr\!\left(
E_{n+1}^R=1
\mid
S_{n+1}^R(\lambda_R)=1
\right),
\label{eq:router_mfdr}
\end{equation}
and the router threshold is calibrated to satisfy
\[
\mathrm{mFDR}_R(\lambda_R)
\leq
\beta,
\]
where \(\beta\in(0,1)\) is the configured routing-risk target.

For specialist \(k\), the relevant population is the operational routed stream induced
by the fixed router threshold \(\lambda_R\).
Its accepted-case risk is
\begin{equation}
\mathrm{mFDR}_k(\lambda_k;\lambda_R)
=
\Pr\!\left(
E_{n+1}^k=1
\mid
S_{n+1}^R(\lambda_R)=1,\,
\hat r_{n+1}=k,\,
S_{n+1}^k(\lambda_k)=1
\right),
\label{eq:specialist_mfdr}
\end{equation}
and the specialist threshold is calibrated to satisfy
\[
\mathrm{mFDR}_k(\lambda_k;\lambda_R)
\leq
\alpha_k,
\]
where \(\alpha_k\in(0,1)\) denotes the pathway-specific specialist-risk target.
In the main analyses, we use a common target
\(\alpha_k=\alpha\) for all \(K\) specialists while calibrating a separate
threshold for each pathway.

We utilize the LEC calibration rule and finite-sample correction introduced previously~\citep{wang2026lec}. 
Here, that rule is applied to two distinct correctness definitions: routing correctness and specialist correctness that requires both correct routing and correct diagnosis, as defined in Eq.~\eqref{eq:specialist_error}. 
Router calibration is performed first; fixing its threshold determines the population on which each specialist’s acceptance threshold is then calibrated. This sequential construction connects separate routing and pathway risk targets through the operational routed streams. The calibration mechanism is inherited from LEC; the workflow-specific risk formulation and calibration protocol are developed for the present clinical-imaging system. 
For a generic calibration problem with uncertainty score \(u_i\), correctness
indicator \(A_i\in\{0,1\}\), acceptance rule
\(S_i(\lambda)=\mathbf{1}\{u_i\leq\lambda\}\), and target risk level
\(\gamma\), the sample-level LEC loss is
\begin{equation}
l_i(\lambda;\gamma)
=
S_i(\lambda)(1-A_i-\gamma)
=
\mathbf{1}\{A_i=0,u_i\leq\lambda\}
-
\gamma\mathbf{1}\{u_i\leq\lambda\}.
\label{eq:lec_loss}
\end{equation}
Let \(\Lambda\) denote the ordered set of candidate thresholds obtained from the
finite uncertainty scores in the corresponding calibration stream.
The finite-sample corrected feasible set is
\begin{equation}
\mathcal F(\gamma)
=
\left\{
\lambda\in\Lambda:
\sum_{i=1}^{n}l_i(\lambda;\gamma)\leq-1
\right\},
\label{eq:lec_feasible_set}
\end{equation}
and, whenever \(\mathcal F(\gamma)\neq\varnothing\), the calibrated threshold is
\begin{equation}
\widehat{\lambda}(\gamma)
=
\max\mathcal F(\gamma).
\label{eq:lec_threshold}
\end{equation}
Thus, Eqs.~\eqref{eq:lec_feasible_set}--\eqref{eq:lec_threshold} select the largest
nested acceptance set supported by the corrected risk constraint.
The inclusive acceptance rule retains all scores tied at a selected threshold. For router calibration, \(A_i=A_i^R\) and \(\gamma=\beta\); for specialist \(k\),
\(A_i=A_i^k\) on the routed calibration stream
\(D_k^{\mathrm{route}}(C_S;\lambda_R)\) and \(\gamma=\alpha_k\). The reporting target and implemented specialist calibration target are identical throughout the current experiment. At the primary point, both equal \(0.20\); in the specialist-target sensitivity analysis, each displayed value of \(\alpha\) is used directly for calibration.

If no candidate threshold satisfies the corrected calibration constraint, the
corresponding decision point is declared infeasible.
An empty routed specialist calibration stream is likewise treated as infeasible.
In either case, no AI decision is accepted at that decision point and the
corresponding samples are referred for human review.
The accepted-case risk is then undefined rather than assigned a value of zero.

The validity result applies separately to each calibration call.
Patient-disjoint splitting alone does not establish exchangeability of calibration losses. One decision per genuine independent patient can remove within-patient replication, but the decision-construction and sampling rules still matter. In all-decision analyses, exchangeability of patient clusters does not imply exchangeability of their correlated records, and cluster sizes affect weighting. No additional cluster-level theorem is asserted here. For the router, calibration requires exchangeability between the router calibration
samples and future samples to which the fixed router is applied.
For specialist \(k\), the relevant condition is routed-stream exchangeability after
conditioning on the calibrated router threshold: the routed calibration stream must
represent the same distribution of uncertainty scores and correctness indicators as
the operational routed stream encountered during evaluation or deployment.
Subject also to the validity conditions for the stated LEC threshold-selection rule~\citep{wang2026lec}, the intended marginal guarantees are
\begin{equation}
\mathrm{mFDR}_R
\leq
\beta,
\qquad
\mathrm{mFDR}_k
\leq
\alpha_k,
\quad k=1,\ldots,K.
\label{eq:stagewise_guarantees}
\end{equation}

Because the pathway-specific AI-acceptance events are mutually exclusive and jointly
constitute end-to-end AI acceptance, the specialist-level guarantees in
Eq.~\eqref{eq:stagewise_guarantees} further imply
\begin{equation}
\mathrm{mFDR}_{\mathrm{sys}}
\leq
\max_{k\in\{1,\ldots,K\}}\alpha_k.
\label{eq:system_risk_bound}
\end{equation}
When a common specialist target is used, \(\alpha_k=\alpha\),
Eq.~\eqref{eq:system_risk_bound} reduces to
\[
\mathrm{mFDR}_{\mathrm{sys}}
\leq
\alpha.
\]
Accepted misroutes are already included in downstream error, so \(\beta\) is not added to the system bound. The router target \(\beta\) remains a separate guarantee on accepted pathway
assignments; it also determines the size and composition of the routed streams on
which downstream specialist calibration is performed.

These guarantees are marginal over the randomness of the calibration sample and a
future observation.
They do not require the realized empirical error rate to fall below its target in
every random split and do not constitute a simultaneous high-probability guarantee
that all specialist pathways satisfy their targets in every realization.
The assumptions and conditional derivation are given in Supplementary Methods, Section~\ref{sec:supp_validity}.

\subsection{Evaluation design, outcomes and comparator analyses}

Within each repeated partition, all thresholds and feasibility decisions are fixed before held-out evaluation on \(T\).

The primary outcomes are the end-to-end accepted-case error rate and the proportion
of held-out samples managed by the complete AI workflow.
For a held-out sample, an AI-managed decision requires acceptance by both the router
and the selected specialist.
An accepted decision is considered erroneous if either the pathway assignment is
incorrect or, after correct routing, the specialist prediction is incorrect.
The end-to-end accepted-case error rate is therefore
\begin{equation}
\widehat{\mathrm{mFDR}}_{\mathrm{sys}}
=
\frac{N_{\mathrm{AI,error}}}
{N_{\mathrm{AI}}},
\label{eq:empirical_system_mfdr}
\end{equation}
where \(N_{\mathrm{AI,error}}\) and \(N_{\mathrm{AI}}\) denote the numbers of
erroneous and total AI-managed held-out decisions, respectively.
For a realized held-out set, the accepted-error fraction is a false discovery proportion (FDP), used to estimate marginal accepted-case risk; it is not an individual-patient error probability. Overall AI-managed coverage is
\begin{equation}
\widehat{\mathrm{Cov}}_{\mathrm{sys}}
=
\frac{N_{\mathrm{AI}}}{N_{\mathrm{test}}},
\label{eq:system_coverage}
\end{equation}
and the complementary proportion is reported as the human-referral rate.
Risk in Eq.~\eqref{eq:empirical_system_mfdr} and coverage in
Eq.~\eqref{eq:system_coverage} are interpreted jointly because lower accepted-case
risk can be obtained by referring a larger fraction of samples for human review.

Secondary outcomes characterize the behaviour of individual stages and pathways.
These include the router accepted-case error rate and coverage, pathway-specific
specialist accepted-case error rates and conditional coverage, the worst observed
specialist risk, and stage-specific referral rates.
We additionally quantify the proportion of incorrectly routed samples entering each
specialist stream and the residual routing contamination among specialist-accepted
decisions.
Accepted downstream errors are decomposed into routing-induced pathway errors and
within-pathway disease-classification errors.
Calibration feasibility and the effective number of routed calibration samples are
also recorded for each decision point.
Complete metric definitions are provided in Supplementary
Methods, Section~\ref{sec:supp_metrics}.

We compare the proposed two-stage procedure with five workflow constructions using
the same frozen model outputs, uncertainty scores, data partitions and held-out
samples.
Full automation applies no uncertainty-based rejection at either stage.
Router-only rejection calibrates the router at target \(\beta\) but accepts every
prediction from the selected specialist without specialist-stage uncertainty rejection.
Routed specialist-only rejection accepts every router assignment and applies
pathway-specific specialist calibration to the resulting unfiltered routed streams,
including incorrectly routed samples.
The shared-threshold comparator uses the same calibrated router and operational
routed specialist streams as the proposed procedure but replaces the
pathway-specific specialist thresholds with a single threshold calibrated from pooled
specialist data.
The oracle-clean comparator uses the same calibrated router but removes incorrectly
routed samples from each specialist calibration stream using the reference pathway
labels; the resulting thresholds are nevertheless evaluated on the complete
operational held-out routed streams.
These comparators isolate the contributions of router-level rejection,
specialist-level rejection, pathway-specific calibration and calibration on the
operational routed population.

We perform sensitivity analyses for both stage-specific risk targets.
To examine the effect of routing strictness, \(\beta\) is varied while the common
specialist target \(\alpha\) is fixed.
For every value of \(\beta\), the router threshold is recalibrated, the resulting
specialist calibration streams are reconstructed from \(C_S\), and all
pathway-specific specialist thresholds are recalibrated before held-out evaluation.
Thus, changing the router operating point is allowed to modify both the size and the
composition of the downstream calibration populations.

To examine specialist-level selectivity, \(\alpha\) is varied while the calibrated
router operating point is fixed.
The routed specialist calibration streams therefore remain unchanged, whereas a new
threshold is calibrated separately for each specialist at every value of \(\alpha\).

We additionally evaluate sensitivity to the fraction of calibration patient clusters retained.
Across the evaluated retained fractions, the complete router and
specialist calibration procedure is repeated from the beginning, and risk, coverage,
threshold variability and pathway-specific calibration infeasibility are recorded.
This analysis assesses how the available calibration evidence affects the stability
and operational feasibility of the risk-controlled workflow.

An illustrative utility analysis compares the workflows under assumed error and referral penalties; it does not measure clinical benefit or cost-effectiveness.
Comparator definitions, sensitivity settings and the utility function are in Supplementary Methods, Section~\ref{sec:supp_comparators}.

\subsection{Statistical analysis}
\label{sec:statistical_analysis}

Primary estimates give equal weight to one uniformly sampled dataset-defined decision per included patient. Sensitivity analyses retain all decisions with patient-clustered uncertainty or restrict to patient- and volume-scoped labels. Per-partition decision counts are distinct from source-cohort unique-patient totals.

The estimators in Supplementary Methods, Section~\ref{sec:supp_metrics}, pool numerators and denominators over partitions. Figure- and table-level estimates are provided in the Source Data workbook; Supplementary Table~\ref{tab:contamination} reports proportions, not underlying decision counts. Repeated held-out decisions across overlapping partitions are not independent patients or 500 independent cohorts. The bootstrap resampling distribution described below jointly varies the partition and within-role patient sample.

The resampling analysis comprises 1,000 patient-cluster bootstrap replicates with 2,211 held-out primary decisions per replicate. In the versioned implementation, each replicate draws a fresh source-capped patient partition, then resamples patients with replacement within each mutually exclusive role and source stratum. Duplicate copies of a patient carry the same uniformly selected genuine decision. Router and specialist thresholds are recalibrated, and one held-out split is evaluated per replicate. The empirical 2.5th and 97.5th percentiles summarize joint partition and patient-resampling variability of this recalibrated single-split procedure, conditional on the frozen export cohort, fitted models and configured source cap and role allocation. They are presented alongside the pooled 500-partition point estimates; this is not a nested bootstrap confidence procedure for that pooled estimator, and no confidence coverage for the pooled estimator is asserted.

Infeasible calibration invokes reject-all, contributing zero coverage at the affected gate or pathway. Undefined zero-acceptance risks are omitted only from the relevant risk quantiles; coverage remains included. Proposed and routed specialist-only workflows share each replicate, and paired differences are formed before taking their percentiles. Paired pathway-risk differences are estimable in 988 replicates for D0, 999 for D1, 994 for D3 and 999 for D9, and in all 1,000 replicates for the other pathways. Overlap of individual-method intervals is not a test of a method difference.

Accepted-case risk with no accepted decisions is undefined. Under the implemented calibration rule, infeasibility produces universal referral at that decision point; threshold variability is summarized only over feasible calls. Pathway target attainment is descriptive, not a simultaneous confidence statement. Random partitioning uses seed 20260929; models and inference scores are fixed across all partitions and bootstrap replicates.



\subsection{Ethics and data governance}
This retrospective methodological study is a secondary computational analysis of previously collected, de-identified medical-imaging datasets released by their respective providers. It involved no new recruitment, prospective intervention, direct patient interaction or attempt at re-identification. Data were accessed and used under the conditions specified by each provider; the present project stores derived prediction-level records and does not redistribute source images. Ethics, consent and data-governance information for the original collections is provided by the corresponding source studies and repositories summarized in Supplementary Methods, Section~\ref{sec:supp_access}.

\section*{Data availability}
This study analysed ten previously released, de-identified, third-party medical-imaging datasets: LungHist700, BreakHis, COVID\_CT, LDFC, ImageCHD, ChestX\_ray14, CBIS-DDSM, BUS-BRA, PU2756 and ACDC. Persistent provider records, dataset identifiers and the applicable access and reuse conditions are listed in Supplementary Methods, Section~\ref{sec:supp_access}. Source images are not redistributed with this Article and must be obtained from the respective providers under their original terms.

The calibration analysis was performed from internally retained, frozen prediction-level JSON exports. Dataset-provided patient identifiers were used only to maintain patient grouping during development, calibration, evaluation and bootstrap resampling. Original provider identifiers, source filenames, file paths and imaging identifiers are not included in the article Source Data or other public manuscript files. The numerical data underlying all data-bearing figures and tables are provided with this paper in \texttt{Source\_Data.xlsx}. That workbook contains figure- and table-level numerical values only and contains no source images or record-level patient identifiers.

\section*{Code availability}
A public versioned snapshot containing code for dataset preparation, adapter development, frozen-model inference, sequential LEC calibration, routed comparisons, patient-cluster resampling, metric calculation and figure and table generation is available at \url{https://github.com/tanbinyu/clinical-triage-lec} under the MIT License. The code version corresponding to this manuscript is identified by commit \texttt{cd1f9eeab9b763a6a72412b4e9eb631772b071ae}. This snapshot includes the primary configuration---a cap of 1,850 eligible downstream patients per source and router/specialist/test fractions of 0.30/0.30/0.40, with aggregate role totals of 1,659/1,659/2,211---together with tools for generating and validating the run-specific eligibility, allocation, environment and result-provenance manifest. A completed run-specific manifest and the restricted frozen prediction exports are supplied through controlled editor/reviewer access rather than redistributed in the public repository. Source medical images, provider identifiers, foundation-model checkpoints and trained adapters are not redistributed through this repository; access to datasets and weights remains subject to provider terms.

\renewcommand{\bibsection}{\section*{\refname}\addcontentsline{toc}{section}{\refname}}

\section*{Funding}
This work was supported by the Noncommunicable Chronic Diseases-National Science and Technology Major Project (grant nos. 2025ZD0551300 and 2025ZD0551302) and the National Natural Science Foundation of China (grant no. 62276052).

The funders had no role in the study design, data collection, analysis, interpretation, manuscript preparation, or decision to publish.

\section*{Author contributions}
Zhiyuan Wang, Binyu Tan and Yu Wang contributed equally to study conception, methodology, software, formal analysis, validation, visualization and preparation of the original draft. Junyi Shen and Li Jiang contributed clinical interpretation, validation and review of the manuscript. Xiaofeng Zhu, Kaidi Xu and Heng Tao Shen contributed methodology, supervision and manuscript review. Xiaoshuang Shi conceived and supervised the study, administered the project, acquired funding and revised the manuscript.

\section*{Competing interests}
The authors declare no competing interests.

\clearpage
\setcounter{section}{0}
\setcounter{equation}{0}
\setcounter{figure}{0}
\setcounter{table}{0}
\renewcommand{\theHsection}{supp.\arabic{section}}
\renewcommand{\theHsubsection}{\theHsection.\arabic{subsection}}
\renewcommand{\theHsubsubsection}{\theHsubsection.\arabic{subsubsection}}
\renewcommand{\theHequation}{supp.\arabic{equation}}
\renewcommand{\theHfigure}{supp.\arabic{figure}}
\renewcommand{\theHtable}{supp.\arabic{table}}
\renewcommand{\theequation}{S\arabic{equation}}
\renewcommand{\figurename}{Supplementary Fig.}
\renewcommand{\tablename}{Supplementary Table}
\renewcommand{\refname}{Supplementary References}
\pdfbookmark[0]{Supplementary Information}{supplement}
\begin{center}
{\Large\bfseries Supplementary Information\par}
\vspace{0.8em}
\end{center}

\vspace{1.5em}
\noindent This Supplementary Information contains Supplementary Results, Supplementary Methods, five supplementary figures and six supplementary tables.
\vspace{1.5em}

\section{Supplementary Results}
\label{sec:supp_results}
\suppressfloats[t]
The evaluated artificial intelligence (AI) workflow first assigns a diagnostic pathway with a router and then applies the selected specialist. Either stage may reject its output and refer the decision for human review. The proposed workflow uses linear expectation constraints (LEC)~\citep{si-wang2026lec} to calibrate acceptance on the decisions that actually reach each stage, including misroutes in specialist calibration. We call these populations routed streams. The targets \(\beta\) and \(\alpha\) concern accepted routing and specialist errors, respectively. Accepted-case risk is the erroneous fraction of accepted decisions; AI-managed coverage is the fraction accepted by both stages. The 95\% patient-cluster bootstrap percentile intervals summarize the partitioning and resampling variability described in Supplementary Methods, Section~\ref{sec:supp_statistics}; they do not provide individual-patient guarantees.

The primary analysis samples one dataset-defined decision per included patient. Source balancing caps the eligible downstream sample at 1,850 patients per source; it reduces dominance by large sources without giving every source equal weight or reproducing clinical prevalence. In each repetition, the 5,529 included patients are allocated without overlap to router calibration \(C_R\), specialist calibration \(C_S\) and held-out evaluation \(T\), with 1,659, 1,659 and 2,211 patients, respectively. Routed specialist-only rejection is the comparator that retains specialist rejection while accepting every router assignment.

\subsection{Detailed performance at the primary operating point}
\label{sec:supp_results_pathway}
At specialist target \(\alpha=0.20\) and router target \(\beta=0.01\), under source-balanced sampling, the primary one-decision-per-patient analysis reports Proposed LEC error \(0.170\) (95\% patient-cluster bootstrap percentile interval, \(0.139\)--\(0.198\)), coverage \(0.797\) (\(0.681\)--\(0.824\)) and referral \(0.203\). The all-decision patient-clustered analysis reports error \(0.137\) (\(0.097\)--\(0.197\)) and coverage \(0.838\) (\(0.775\)--\(0.874\)). In the strict patient/volume subset, error is \(0.178\) (\(0.130\)--\(0.215\)) and coverage is \(0.772\) (\(0.302\)--\(0.810\)). These are different estimands: the primary analysis gives equal weight to one sampled dataset-defined decision per included patient, the all-decision analysis retains correlated decisions with patient-clustered inference, and the strict subset retains only patient- or volume-scoped labels. The selected router target is feasible throughout the primary reference analysis, while uncertainty remains widest for small pathways and the strict subset.
\clearpage
\begin{table}[!t]
\centering
\caption{\textbf{Patient-clustered system performance and analysis-unit robustness at the primary operating point.} Results use $\alpha=0.20$ and $\beta=0.01$ across $B=500$ patient-disjoint partitions. Source-balanced patient sampling was applied before calibration/test role assignment. Entries are pooled estimates over the 500 partitions, and displayed method-specific intervals are 95\% patient-cluster bootstrap percentile intervals from 1,000 source-dataset-stratified, split-respecting procedure replicates. The specialist and router targets are $\alpha$ and $\beta$, respectively. System marginal false discovery rate (mFDR) denotes the empirical accepted-case error fraction in this table; AI-managed coverage is the accepted fraction of all test decisions, and referral is its complement. Accepted wrong-route contamination is the wrong-pathway fraction conditional on final acceptance. LEC, linear expectation constraints. Percentile intervals summarize joint partitioning and within-role patient-resampling variability of a recalibrated single-split procedure; they are not bootstrap confidence intervals for the pooled 500-partition estimator (Supplementary Methods, Section~\ref{sec:supp_statistics}).}
\label{tab:system_summary}
\textbf{a, Accepted-case error and coverage.}\par\smallskip
\begin{adjustbox}{max width=\textwidth,center}
\small
\setlength{\tabcolsep}{3pt}
\renewcommand{\arraystretch}{1.15}
\begin{tabular}{llcc}
\toprule
Analysis & Method & \makecell{System error\\(95\% interval)} & \makecell{Coverage\\(95\% interval)} \\
\midrule
\makecell[l]{One decision\\per patient} & Proposed LEC & \makecell{0.170\\{[0.139, 0.198]}} & \makecell{0.797\\{[0.681, 0.824]}} \\
\makecell[l]{One decision\\per patient} & \makecell[l]{Routed\\specialist-only} & \makecell{0.182\\{[0.149, 0.212]}} & \makecell{0.810\\{[0.778, 0.837]}} \\
\makecell[l]{All decisions\\(patient clustered)} & Proposed LEC & \makecell{0.137\\{[0.097, 0.197]}} & \makecell{0.838\\{[0.775, 0.874]}} \\
\makecell[l]{All decisions\\(patient clustered)} & \makecell[l]{Routed\\specialist-only} & \makecell{0.161\\{[0.109, 0.240]}} & \makecell{0.862\\{[0.815, 0.889]}} \\
\makecell[l]{Strict patient/\\volume subset} & Proposed LEC & \makecell{0.178\\{[0.130, 0.215]}} & \makecell{0.772\\{[0.302, 0.810]}} \\
\makecell[l]{Strict patient/\\volume subset} & \makecell[l]{Routed\\specialist-only} & \makecell{0.184\\{[0.138, 0.228]}} & \makecell{0.788\\{[0.746, 0.825]}} \\
\bottomrule
\end{tabular}
\end{adjustbox}
\par\medskip
\textbf{b, Accepted routing contamination and referral.}\par\smallskip
\begin{adjustbox}{max width=\textwidth,center}
\small
\setlength{\tabcolsep}{3pt}
\renewcommand{\arraystretch}{1.15}
\begin{tabular}{llcc}
\toprule
Analysis & Method & \makecell{Accepted wrong-route\\(95\% interval)} & Referral \\
\midrule
\makecell[l]{One decision\\per patient} & Proposed LEC & \makecell{0.005\\{[0.001, 0.010]}} & 0.203 \\
\makecell[l]{One decision\\per patient} & \makecell[l]{Routed\\specialist-only} & \makecell{0.030\\{[0.017, 0.044]}} & 0.190 \\
\makecell[l]{All decisions\\(patient clustered)} & Proposed LEC & \makecell{0.005\\{[0.002, 0.008]}} & 0.162 \\
\makecell[l]{All decisions\\(patient clustered)} & \makecell[l]{Routed\\specialist-only} & \makecell{0.036\\{[0.016, 0.094]}} & 0.138 \\
\makecell[l]{Strict patient/\\volume subset} & Proposed LEC & \makecell{0.005\\{[0.000, 0.012]}} & 0.228 \\
\makecell[l]{Strict patient/\\volume subset} & \makecell[l]{Routed\\specialist-only} & \makecell{0.026\\{[0.011, 0.046]}} & 0.212 \\
\bottomrule
\end{tabular}
\end{adjustbox}
\end{table}

Pathway risks and the two coverage denominators are reported in Supplementary Table~\ref{tab:per_disease_risk}. All ten Proposed LEC point estimates are below \(0.20\), while seven 95\% intervals extend above it. End-to-end coverage divides accepted decisions by all test decisions assigned to the predicted pathway, whereas conditional specialist coverage divides accepted decisions by router-accepted decisions in that pathway.
\begin{table}[!t]
\centering
\caption{\textbf{Patient-clustered pathway-specific accepted-decision risk and retention at the primary operating point.} Proposed LEC uses specialist target $\alpha=0.20$ and router target $\beta=0.01$ across $B=500$ patient-disjoint partitions. Source-balanced patient sampling was applied before calibration/test role assignment. Routed specialist-only uses the same router assignments and routed specialist outputs but disables router abstention. Predicted-pathway end-to-end retention divides final accepted decisions by all test decisions assigned to the predicted pathway; conditional specialist retention divides them by router-accepted decisions in that pathway. Entries are pooled estimates over the 500 partitions. Method-specific intervals are 95\% patient-cluster bootstrap percentile intervals from 1,000 source-dataset-stratified, split-respecting procedure replicates; only the Proposed LEC minus routed specialist-only $\Delta$mFDR intervals are paired differences. Here mFDR denotes empirical accepted-case error; LEC, linear expectation constraints; CT, computed tomography; MRI, magnetic resonance imaging. Intervals for pathway differences are exploratory and are not adjusted for multiple comparisons. Paired-risk intervals use 988, 999, 994 and 999 estimable replicates for D0, D1, D3 and D9, respectively, and 1,000 for each remaining pathway; D0--D9 follow the row order. Percentile intervals summarize joint partitioning and within-role patient-resampling variability of a recalibrated single-split procedure; they are not bootstrap confidence intervals for the pooled 500-partition estimator (Supplementary Methods, Section~\ref{sec:supp_statistics}).}
\label{tab:per_disease_risk}
\small
\setlength{\tabcolsep}{3pt}
\renewcommand{\arraystretch}{1.12}
\textbf{a, Accepted-decision risk.}\par\smallskip
\begin{adjustbox}{max width=\textwidth,center}
\begin{tabular}{lccc}
\toprule
Pathway & \makecell{LEC error\\(95\% interval)} & \makecell{Routed specialist-only\\error (95\% interval)} & \makecell{$\Delta$error\\(95\% interval)} \\
\midrule
\makecell[l]{Pathology\\lung cancer} & \makecell{0.021\\{[0.000, 0.154]}} & \makecell{0.099\\{[0.000, 0.400]}} & \makecell{-0.078\\{[-0.389, 0.000]}} \\
\makecell[l]{Pathology\\breast cancer} & \makecell{0.055\\{[0.000, 0.218]}} & \makecell{0.133\\{[0.000, 0.333]}} & \makecell{-0.077\\{[-0.305, 0.068]}} \\
\makecell[l]{CT\\pneumonia} & \makecell{0.131\\{[0.024, 0.228]}} & \makecell{0.180\\{[0.038, 0.307]}} & \makecell{-0.049\\{[-0.154, 0.054]}} \\
\makecell[l]{CT\\pulmonary nodule\\malignancy} & \makecell{0.134\\{[0.000, 0.417]}} & \makecell{0.137\\{[0.000, 0.451]}} & \makecell{-0.002\\{[-0.201, 0.250]}} \\
\makecell[l]{CT\\congenital heart\\disease} & \makecell{0.144\\{[0.000, 0.393]}} & \makecell{0.143\\{[0.000, 0.429]}} & \makecell{0.001\\{[-0.182, 0.204]}} \\
\makecell[l]{Chest X-ray\\thoracic findings} & \makecell{0.195\\{[0.124, 0.272]}} & \makecell{0.195\\{[0.121, 0.272]}} & \makecell{0.000\\{[-0.016, 0.026]}} \\
\makecell[l]{Mammography\\breast-lesion\\malignancy} & \makecell{0.142\\{[0.097, 0.184]}} & \makecell{0.160\\{[0.109, 0.204]}} & \makecell{-0.018\\{[-0.037, -0.002]}} \\
\makecell[l]{Ultrasound\\breast cancer} & \makecell{0.180\\{[0.107, 0.240]}} & \makecell{0.195\\{[0.112, 0.285]}} & \makecell{-0.015\\{[-0.088, 0.042]}} \\
\makecell[l]{Ultrasound\\pulmonary-tumour\\malignancy} & \makecell{0.198\\{[0.126, 0.267]}} & \makecell{0.198\\{[0.125, 0.267]}} & \makecell{-0.000\\{[-0.020, 0.029]}} \\
\makecell[l]{Cardiac MRI\\five-class cardiac\\diagnosis} & \makecell{0.061\\{[0.000, 0.175]}} & \makecell{0.130\\{[0.000, 0.277]}} & \makecell{-0.069\\{[-0.220, 0.025]}} \\
\bottomrule
\end{tabular}
\end{adjustbox}
\end{table}

\begin{table}[!t]
\ContinuedFloat
\centering
\caption{\textbf{Patient-clustered pathway-specific performance, continued.} \textbf{b}, Predicted-pathway end-to-end retention divides accepted decisions by all decisions assigned to that predicted pathway; conditional specialist retention uses only router-accepted decisions. Intervals are 95\% patient-cluster bootstrap percentile intervals with the resampling interpretation and target levels stated in panel a.}
\textbf{b, Retention.}\par\smallskip
\begin{adjustbox}{max width=\textwidth,center}
\begin{tabular}{lcc}
\toprule
Pathway & \makecell{Predicted-pathway\\retention (95\% interval)} & \makecell{Conditional specialist\\retention $\mid R$ (95\% interval)} \\
\midrule
\makecell[l]{Pathology\\lung cancer} & \makecell{0.711\\{[0.278, 1.000]}} & \makecell{0.928\\{[0.385, 1.000]}} \\
\makecell[l]{Pathology\\breast cancer} & \makecell{0.815\\{[0.500, 1.000]}} & \makecell{0.959\\{[0.652, 1.000]}} \\
\makecell[l]{CT\\pneumonia} & \makecell{0.893\\{[0.714, 0.964]}} & \makecell{0.984\\{[0.895, 1.000]}} \\
\makecell[l]{CT\\pulmonary nodule\\malignancy} & \makecell{0.687\\{[0.400, 0.923]}} & \makecell{0.817\\{[0.520, 1.000]}} \\
\makecell[l]{CT\\congenital heart\\disease} & \makecell{0.712\\{[0.474, 0.919]}} & \makecell{0.841\\{[0.581, 1.000]}} \\
\makecell[l]{Chest X-ray\\thoracic findings} & \makecell{0.708\\{[0.593, 0.777]}} & \makecell{0.741\\{[0.672, 0.815]}} \\
\makecell[l]{Mammography\\breast-lesion\\malignancy} & \makecell{0.976\\{[0.860, 0.993]}} & \makecell{0.998\\{[0.981, 1.000]}} \\
\makecell[l]{Ultrasound\\breast cancer} & \makecell{0.873\\{[0.742, 0.913]}} & \makecell{0.993\\{[0.944, 1.000]}} \\
\makecell[l]{Ultrasound\\pulmonary-tumour\\malignancy} & \makecell{0.698\\{[0.580, 0.763]}} & \makecell{0.742\\{[0.677, 0.806]}} \\
\makecell[l]{Cardiac MRI\\five-class cardiac\\diagnosis} & \makecell{0.894\\{[0.680, 1.000]}} & \makecell{0.974\\{[0.818, 1.000]}} \\
\bottomrule
\end{tabular}
\end{adjustbox}
\end{table}

Supplementary Table~\ref{tab:contamination} reports pathway-level routing-contamination proportions over the 500 held-out evaluations. These summaries contain repeated held-out appearances across partitions and are not estimates from 500 independent cohorts. Error shares and contamination vary by pathway; specialist rejection reduces wrong-route contamination in every pathway.
\begin{table}[!t]
\centering
\caption{\textbf{Patient-clustered routing contamination and accepted-error decomposition.} Held-out proportions quantify wrong-pathway routing before specialist rejection, contamination among accepted AI-managed decisions, and the contribution of routing errors to accepted errors across the repeated partitions. $\rho^{route}$ is the wrong-pathway fraction among router-accepted decisions; $\rho^{acc}$ is the wrong-pathway fraction conditional on final acceptance. Wrong-route referral is conditional on an incoming misroute, and route-error share is the routing-error fraction of accepted errors. CT, computed tomography; MRI, magnetic resonance imaging. Displayed IDs 0--9 are zero-based pathway labels, distinct from the one-based formal index \(k\).}
\label{tab:contamination}
\begin{adjustbox}{max width=\textwidth,center}
\small
\setlength{\tabcolsep}{3pt}
\renewcommand{\arraystretch}{1.12}
\begin{tabular}{rlcccc}
\toprule
ID & Pathway & $\rho^{route}$ & $\rho^{acc}$ & \makecell{Wrong-route\\referral} & \makecell{Route-error\\share} \\
\midrule
0 & \makecell[l]{Pathology\\lung cancer} & 0.010 & 0.003 & 0.758 & 0.129 \\
1 & \makecell[l]{Pathology\\breast cancer} & 0.014 & 0.006 & 0.630 & 0.100 \\
2 & \makecell[l]{CT\\pneumonia} & 0.011 & 0.009 & 0.180 & 0.072 \\
3 & \makecell[l]{CT\\pulmonary nodule\\malignancy} & 0.054 & 0.013 & 0.798 & 0.099 \\
4 & \makecell[l]{CT\\congenital heart\\disease} & 0.015 & 0.005 & 0.746 & 0.032 \\
5 & \makecell[l]{Chest X-ray\\thoracic findings} & 0.004 & 0.001 & 0.800 & 0.006 \\
6 & \makecell[l]{Mammography\\breast-lesion\\malignancy} & 0.004 & 0.003 & 0.311 & 0.018 \\
7 & \makecell[l]{Ultrasound\\breast cancer} & 0.020 & 0.015 & 0.215 & 0.086 \\
8 & \makecell[l]{Ultrasound\\pulmonary-tumour\\malignancy} & 0.010 & 0.002 & 0.851 & 0.010 \\
9 & \makecell[l]{Cardiac MRI\\five-class cardiac\\diagnosis} & 0.014 & 0.009 & 0.350 & 0.153 \\
\bottomrule
\end{tabular}
\end{adjustbox}
\end{table}

The dataset--pathway mapping and source-balanced downstream allocation are reported in Supplementary Table~\ref{tab:dataset_summary}. The source cohorts contain 129,834 dataset-defined decisions from 36,935 dataset-identified patients across ten sources. Dataset-provided identifiers, prefixed by source, separate the fixed adapter-training, adapter-validation and downstream pools and the three roles within each downstream repetition. This identifier separation does not independently establish the absence of biological overlap between separately released datasets. Supplementary Table~\ref{tab:split_counts} gives the fixed development counts and a reference subdivision of the downstream pool before source balancing; its \(C_R\), \(C_S\) and \(T\) columns are not cumulative counts over the 500 repetitions.
\begin{table}[!t]
\centering
\caption{\textbf{Source cohorts, reference-label distributions and repeated source-balanced downstream allocation.} Cohort totals are calculated from the frozen inference exports before source balancing. The one-time adapter-development allocation and a reference subdivision of the fixed downstream pool are reported in Supplementary Table~\ref{tab:split_counts}. For each repeated downstream experiment, up to 1,850 eligible patients are sampled without replacement from each source; smaller eligible strata are retained in full. The resulting 5,529 patients are assigned without overlap to router calibration ($C_R$), specialist calibration ($C_S$) and held-out evaluation ($T$) in relative proportions 0.30/0.30/0.40, giving aggregate role totals of 1,659/1,659/2,211. The last three columns of panel a are per-partition counts, not permanent patient roles or totals accumulated over repetitions. Because the primary analysis selects one decision per patient after assignment, these patient counts are also the primary decision counts. Class distributions are decision-level reference-label counts before source balancing. ImageCHD and ChestX\_ray14 are multi-label tasks, so their positive counts can sum to more than the number of decisions; ``none'' denotes an empty label set.}
\label{tab:dataset_summary}

\textbf{a, Cohort size and primary role allocation.}\par\smallskip
\begin{adjustbox}{max width=\textwidth,center}
\small
\setlength{\tabcolsep}{3pt}
\renewcommand{\arraystretch}{1.15}
\begin{tabular}{lrrrrrr}
\toprule
Source & Patients & Decisions & Included & $C_R$ & $C_S$ & $T$ \\
\midrule
LungHist700 & 45 & 691 & 27 & 8 & 8 & 11 \\
BreakHis & 82 & 7,909 & 49 & 14 & 15 & 20 \\
COVID\_CT & 271 & 812 & 163 & 49 & 49 & 65 \\
LDFC & 86 & 308 & 52 & 16 & 15 & 21 \\
ImageCHD & 110 & 110 & 66 & 20 & 20 & 26 \\
ChestX\_ray14 & 30,805 & 112,120 & 1,850 & 555 & 555 & 740 \\
CBIS-DDSM & 1,566 & 3,103 & 940 & 282 & 282 & 376 \\
BUS-BRA & 1,064 & 1,875 & 639 & 192 & 192 & 255 \\
PU2756 & 2,756 & 2,756 & 1,653 & 496 & 496 & 661 \\
ACDC & 150 & 150 & 90 & 27 & 27 & 36 \\
Total & 36,935 & 129,834 & 5,529 & 1,659 & 1,659 & 2,211 \\
\bottomrule
\end{tabular}
\end{adjustbox}
\par\medskip
\textbf{b, Pathway, model and label scope.}\par\smallskip
\begin{adjustbox}{max width=\textwidth,center}
\small
\setlength{\tabcolsep}{3pt}
\renewcommand{\arraystretch}{1.15}
\begin{tabular}{llll}
\toprule
Source & Pathway & Model & Label scope \\
\midrule
LungHist700 & Lung cancer & UNI & Image \\
BreakHis & Breast cancer & UNI & Patient \\
COVID\_CT & Pneumonia/COVID-19 & DINOv2-large & Patient \\
LDFC & Pulmonary-nodule malignancy & DINOv2-large & Nodule \\
ImageCHD & Congenital heart disease & DINOv2-large & Volume \\
ChestX\_ray14 & Thoracic findings & RAD-DINO & Image \\
CBIS-DDSM & Breast-lesion malignancy & RAD-DINO & Lesion \\
BUS-BRA & Breast cancer & USFM & Patient \\
PU2756 & Pulmonary-tumour malignancy & USFM & Patient \\
ACDC & Cardiac diagnosis & CineMA & Patient \\
Total & 10 pathways & 5 model families & Mixed \\
\bottomrule
\end{tabular}
\end{adjustbox}

\end{table}

\begin{table}[!t]
\ContinuedFloat
\centering
\caption{\textbf{Source-cohort reference-label distributions, continued.} \textbf{c}, Counts describe dataset-defined decisions before source balancing. Positive label counts for the two multi-label tasks can exceed their numbers of decisions; ``none'' denotes an empty label set.}
\textbf{c, Decision-level reference-label distribution.}\par\smallskip
\footnotesize
\renewcommand{\arraystretch}{1.04}
\begin{tabular}{@{}lp{0.82\textwidth}@{}}
\toprule
Source & Reference-label counts \\
\midrule
LungHist700 & Adenocarcinoma 280; squamous-cell carcinoma 260; normal 151. \\
BreakHis & Benign 2,480; malignant 5,429. \\
COVID\_CT & Non-COVID 463; COVID-19 349. \\
LDFC & Benign 103; malignant 205. \\
ImageCHD & ASD 32; AVSD 18; VSD 44; TOF 12; PDA 14; TGA 5; CA 6; PuA 16; PAS 3; DORV 8; CAT 4; DAA 5; APVC 6; AAH 3; IAA 3; DSVC 8; none 6. \\
ChestX\_ray14 & Atelectasis 11,559; cardiomegaly 2,776; effusion 13,317; infiltration 19,894; mass 5,782; nodule 6,331; pneumonia 1,431; pneumothorax 5,302; consolidation 4,667; edema 2,303; emphysema 2,516; fibrosis 1,686; pleural thickening 3,385; hernia 227; none 60,361. \\
CBIS-DDSM & Benign 1,728; malignant 1,375. \\
BUS-BRA & Benign 1,268; malignant 607. \\
PU2756 & Benign 1,001; malignant 1,755. \\
ACDC & NOR 30; MINF 30; DCM 30; HCM 30; RV 30. \\
\bottomrule
\end{tabular}

\tabnote{Abbreviations: CT, computed tomography; MRI, magnetic resonance imaging; ASD, atrial septal defect; AVSD, atrioventricular septal defect; VSD, ventricular septal defect; TOF, tetralogy of Fallot; PDA, patent ductus arteriosus; TGA, transposition of the great arteries; CA, coronary anomaly; PuA, pulmonary atresia; PAS, pulmonary artery sling; DORV, double-outlet right ventricle; CAT, common arterial trunk; DAA, double aortic arch; APVC, anomalous pulmonary venous connection; AAH, aortic arch hypoplasia; IAA, interrupted aortic arch; DSVC, double superior vena cava; NOR, normal; MINF, previous myocardial infarction; DCM, dilated cardiomyopathy; HCM, hypertrophic cardiomyopathy; RV, abnormal right ventricle.}
\end{table}
\begin{table}[!t]
\centering
\caption{\textbf{Fixed adapter-development allocation and a reference downstream partition by source.} Within every source, a one-time patient-disjoint split assigns 35\% to adapter training, 5\% to adapter validation and 60\% to the downstream pool. The displayed $C_R$, $C_S$ and $T$ columns give one reproducible 0.30/0.30/0.40 subdivision of that downstream pool, corresponding nominally to 18\%/18\%/24\% of the complete cohort. Integer patient counts use the reference seed 20261019. Every dataset-defined record from a patient follows that patient, so record proportions need not equal patient proportions exactly. In the reported experiment the training and validation subsets remain fixed, whereas the downstream pool is repartitioned for each of 500 repetitions; the displayed downstream columns therefore document a reference partition rather than permanent roles. Counts precede source balancing.}
\label{tab:split_counts}
\textbf{a, Dataset-identified patients.}\par\smallskip
\begin{adjustbox}{max width=\textwidth,center}
\small
\setlength{\tabcolsep}{3pt}
\renewcommand{\arraystretch}{1.15}
\begin{tabular}{lrrrrr}
\toprule
Source & Train & Validation & $C_R$ & $C_S$ & $T$ \\
\midrule
LungHist700 & 16 & 2 & 8 & 8 & 11 \\
BreakHis & 29 & 4 & 15 & 15 & 19 \\
COVID\_CT & 95 & 13 & 49 & 49 & 65 \\
LDFC & 30 & 4 & 16 & 15 & 21 \\
ImageCHD & 39 & 5 & 20 & 20 & 26 \\
ChestX\_ray14 & 10,782 & 1,540 & 5,545 & 5,545 & 7,393 \\
CBIS-DDSM & 548 & 78 & 282 & 282 & 376 \\
BUS-BRA & 372 & 53 & 192 & 192 & 255 \\
PU2756 & 965 & 138 & 496 & 496 & 661 \\
ACDC & 53 & 7 & 27 & 27 & 36 \\
Total & 12,929 & 1,844 & 6,650 & 6,649 & 8,863 \\
\bottomrule
\end{tabular}
\end{adjustbox}
\par\medskip
\textbf{b, Dataset-defined decisions.}\par\smallskip
\begin{adjustbox}{max width=\textwidth,center}
\small
\setlength{\tabcolsep}{3pt}
\renewcommand{\arraystretch}{1.15}
\begin{tabular}{lrrrrr}
\toprule
Source & Train & Validation & $C_R$ & $C_S$ & $T$ \\
\midrule
LungHist700 & 235 & 19 & 138 & 120 & 179 \\
BreakHis & 2,854 & 350 & 1,478 & 1,415 & 1,812 \\
COVID\_CT & 303 & 29 & 159 & 134 & 187 \\
LDFC & 108 & 11 & 59 & 54 & 76 \\
ImageCHD & 39 & 5 & 20 & 20 & 26 \\
ChestX\_ray14 & 39,323 & 5,491 & 20,183 & 20,200 & 26,923 \\
CBIS-DDSM & 1,114 & 154 & 546 & 532 & 757 \\
BUS-BRA & 661 & 97 & 332 & 345 & 440 \\
PU2756 & 965 & 138 & 496 & 496 & 661 \\
ACDC & 53 & 7 & 27 & 27 & 36 \\
Total & 45,655 & 6,301 & 23,438 & 23,343 & 31,097 \\
\bottomrule
\end{tabular}
\end{adjustbox}
\tabnote{Train and Validation are the fixed adapter-development subsets. For every downstream repetition, $C_R$ and $C_S$ are newly assigned for router and specialist risk calibration and $T$ is held out until that repetition's calibration choices have been fixed. A downstream patient may change role across repetitions but cannot occur in more than one role within a repetition. The shown $C_R/C_S/T$ record counts apply only to the reference partition; patient counts sum to 36,935 and record counts to 129,834.}
\end{table}

\subsection{Additional operating-point and comparator analyses}
\label{sec:supp_results_comparators}
\begin{figure}[!t]
\centering
\includegraphics[width=\linewidth]{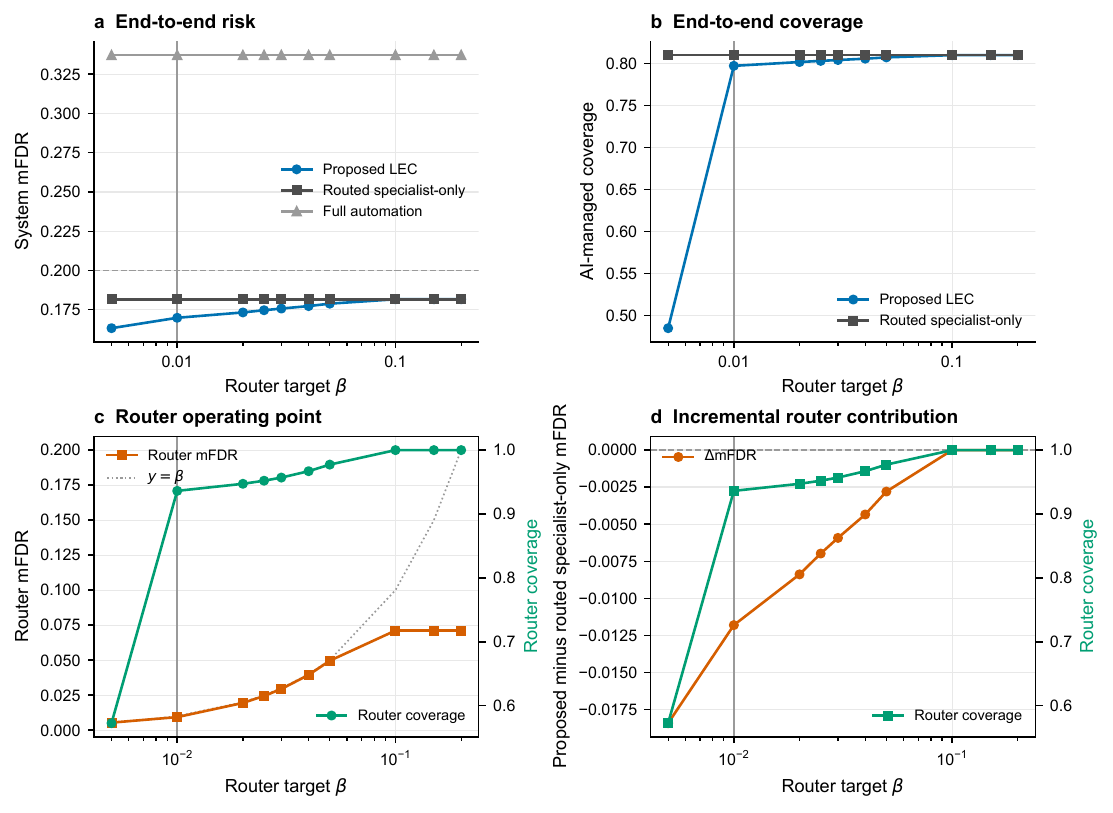}
\caption{\textbf{Incremental contribution of router rejection under source-balanced sampling.} The specialist target is \(\alpha=0.20\), and router and specialist thresholds are recalibrated for every router target. \textbf{a}, System error for Proposed LEC, routed specialist-only and fully automated workflows. \textbf{b}, AI-managed coverage. \textbf{c}, Router error (left axis) and coverage (right axis). \textbf{d}, Proposed-minus-routed-specialist-only system-risk difference (left axis) and router coverage (right axis). The vertical line marks \(\beta=0.01\). Curves are descriptive estimates without uncertainty bands.}
\label{fig:supp_router_contribution}
\end{figure}

The router-target sweep evaluates the incremental effect of the upstream gate. At \(\beta=0.01\), Proposed LEC has system error \(0.1699\) and coverage \(0.7971\), compared with \(0.1817\) and \(0.8099\) for routed specialist-only rejection (Supplementary Fig.~\ref{fig:supp_router_contribution}a,b). As \(\beta\) is relaxed, router coverage approaches one, Proposed LEC converges to routed specialist-only rejection, and the paired point differences approach zero (Supplementary Fig.~\ref{fig:supp_router_contribution}c,d). Full automation remains markedly worse across the grid. The sweep is descriptive and does not provide uncertainty bands at every operating point.

\begin{figure}[!t]
\centering
\includegraphics[width=\linewidth]{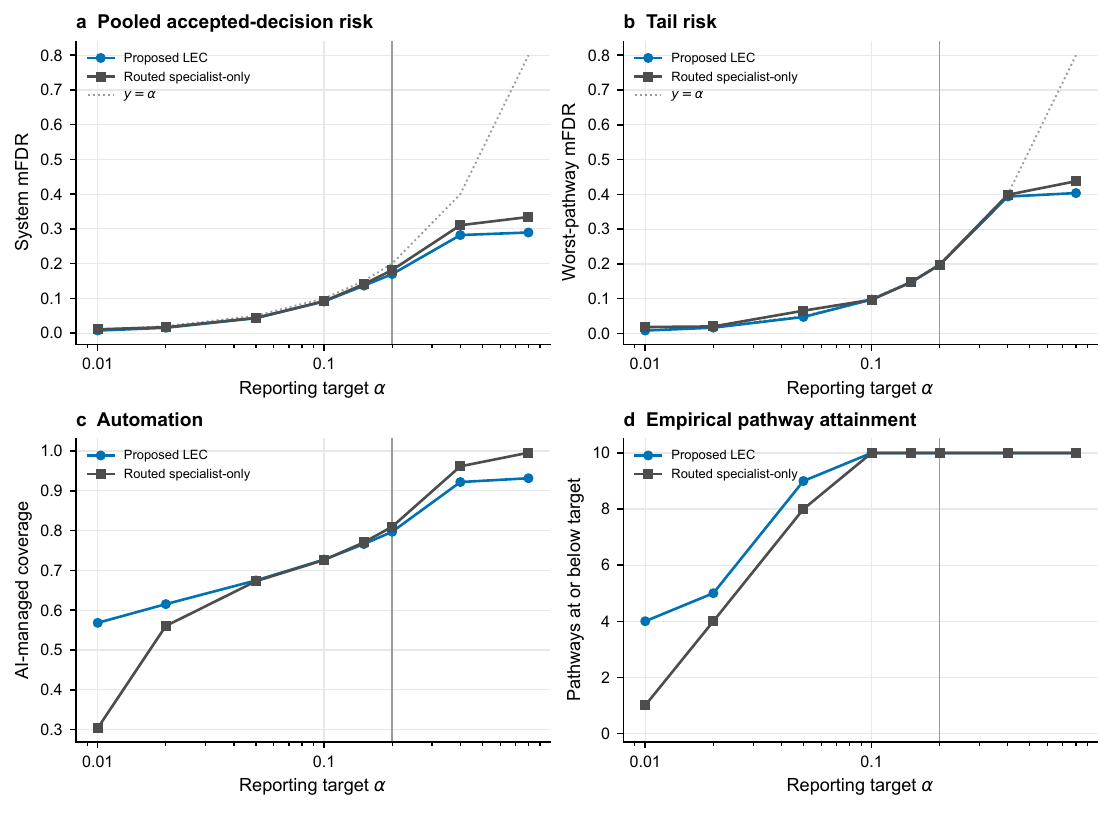}
\caption{\textbf{Specialist-target sensitivity at fixed \(\beta=0.01\) under source-balanced sampling.} Proposed LEC and routed specialist-only rejection are recalibrated and compared across common reporting and calibration targets. \textbf{a}, System accepted-decision error. \textbf{b}, Worst-pathway error. \textbf{c}, AI-managed coverage. \textbf{d}, Number of pathway point estimates at or below the target. Diagonals in a and b indicate target equality; the vertical line marks \(\alpha=0.20\). Points are descriptive estimates without uncertainty intervals.}
\label{fig:supp_alpha_sensitivity}
\end{figure}

Varying the common specialist target from \(0.01\) to \(0.80\) changes system risk, worst-pathway risk and AI-managed coverage (Supplementary Fig.~\ref{fig:supp_alpha_sensitivity}a--c). The calibration input equals the reporting target at every grid point. Proposed LEC has 4/10, 5/10 and 9/10 pathway point estimates at or below target for \(\alpha=0.01\), \(0.02\) and \(0.05\), respectively, and 10/10 from \(\alpha=0.10\) onward; routed specialist-only has 1/10, 4/10 and 8/10 at the three most restrictive points and 10/10 from \(0.10\) onward (Supplementary Fig.~\ref{fig:supp_alpha_sensitivity}d). This sensitivity analysis shows that empirical pathway attainment is operating-point dependent and should not be generalized across all targets.

\subsection{Calibration evidence and operational feasibility}
\label{sec:supp_results_calibration}
At \(\beta=0.01\), the primary reference analysis has no infeasible router partition and no infeasible Proposed LEC pathway--partition cell across the 500 splits. Supplementary Table~\ref{tab:calibration_feasibility} likewise reports complete feasibility for both Proposed LEC and routed specialist-only at the full calibration allocation. Small routed calibration streams remain a source of threshold variability and wide pathway-level intervals.
\begin{table}[!t]
\centering
\caption{\textbf{Patient-clustered calibration thresholds and feasibility at the primary operating point.} Thresholds describe routed Proposed LEC calibration. Routed specialist-only uses the same predicted pathways and specialist scores but calibrates on the complete unfiltered routed streams. Zero-acceptance frequency is the fraction of held-out partitions in which routed specialist-only accepted no decision for that pathway. Results use specialist target $\alpha=0.20$ and router target $\beta=0.01$ across $B=500$ patient-disjoint partitions. Source-balanced patient sampling was applied before calibration/test role assignment. LEC, linear expectation constraints; SD, standard deviation; CT, computed tomography; MRI, magnetic resonance imaging. Feasible columns give numbers of partitions, and infeasible and zero-acceptance columns give fractions of partitions. Displayed IDs 0--9 are zero-based pathway labels, distinct from the one-based formal index \(k\).}
\label{tab:calibration_feasibility}
\textbf{a, Proposed-workflow calibration.}\par\smallskip
\begin{adjustbox}{max width=\textwidth,center}
\small
\setlength{\tabcolsep}{3pt}
\renewcommand{\arraystretch}{1.15}
\begin{tabular}{llccc}
\toprule
ID & Decision point & \makecell{Threshold\\mean (SD)} & \makecell{Feasible\\partitions} & \makecell{Infeasible\\fraction} \\
\midrule
-- & Router & 1.288 (0.100) & 500 & 0.000 \\
0 & \makecell[l]{Pathology\\lung cancer} & 0.764 (0.243) & 500 & 0.000 \\
1 & \makecell[l]{Pathology\\breast cancer} & 0.649 (0.072) & 500 & 0.000 \\
2 & \makecell[l]{CT\\pneumonia} & 0.692 (0.002) & 500 & 0.000 \\
3 & \makecell[l]{CT\\pulmonary nodule\\malignancy} & 0.660 (0.020) & 500 & 0.000 \\
4 & \makecell[l]{CT\\congenital heart\\disease} & 0.679 (0.011) & 500 & 0.000 \\
5 & \makecell[l]{Chest X-ray\\thoracic findings} & 0.626 (0.007) & 500 & 0.000 \\
6 & \makecell[l]{Mammography\\breast-lesion\\malignancy} & 0.692 (0.002) & 500 & 0.000 \\
7 & \makecell[l]{Ultrasound\\breast cancer} & 0.690 (0.004) & 500 & 0.000 \\
8 & \makecell[l]{Ultrasound\\pulmonary-tumour\\malignancy} & 0.622 (0.007) & 500 & 0.000 \\
9 & \makecell[l]{Cardiac MRI\\five-class cardiac\\diagnosis} & 1.299 (0.095) & 500 & 0.000 \\
\bottomrule
\end{tabular}
\end{adjustbox}
\end{table}

\begin{table}[!t]
\ContinuedFloat
\centering
\caption{\textbf{Patient-clustered calibration feasibility and held-out acceptance, continued.} \textbf{b}, Routed specialist-only rejection calibrates on complete unfiltered routed streams. Feasible partitions give the number of successful calibrations among 500 patient-disjoint partitions; zero-acceptance frequency is the fraction of held-out partitions without an accepted decision in that pathway. Targets remain \(\alpha=0.20\) for specialists and \(\beta=0.01\) for the router.}
\textbf{b, Routed specialist-only calibration and held-out acceptance.}\par\smallskip
\begin{adjustbox}{max width=\textwidth,center}
\small
\setlength{\tabcolsep}{3pt}
\renewcommand{\arraystretch}{1.15}
\begin{tabular}{llcc}
\toprule
ID & Decision point & \makecell{Feasible\\partitions} & \makecell{Zero-acceptance\\fraction} \\
\midrule
-- & Router & --- & --- \\
0 & \makecell[l]{Pathology\\lung cancer} & 500 & 0.000 \\
1 & \makecell[l]{Pathology\\breast cancer} & 500 & 0.000 \\
2 & \makecell[l]{CT\\pneumonia} & 500 & 0.000 \\
3 & \makecell[l]{CT\\pulmonary nodule\\malignancy} & 500 & 0.000 \\
4 & \makecell[l]{CT\\congenital heart\\disease} & 500 & 0.000 \\
5 & \makecell[l]{Chest X-ray\\thoracic findings} & 500 & 0.000 \\
6 & \makecell[l]{Mammography\\breast-lesion\\malignancy} & 500 & 0.000 \\
7 & \makecell[l]{Ultrasound\\breast cancer} & 500 & 0.000 \\
8 & \makecell[l]{Ultrasound\\pulmonary-tumour\\malignancy} & 500 & 0.000 \\
9 & \makecell[l]{Cardiac MRI\\five-class cardiac\\diagnosis} & 500 & 0.000 \\
\bottomrule
\end{tabular}
\end{adjustbox}
\end{table}

\begin{figure}[!t]
\centering
\includegraphics[width=\linewidth]{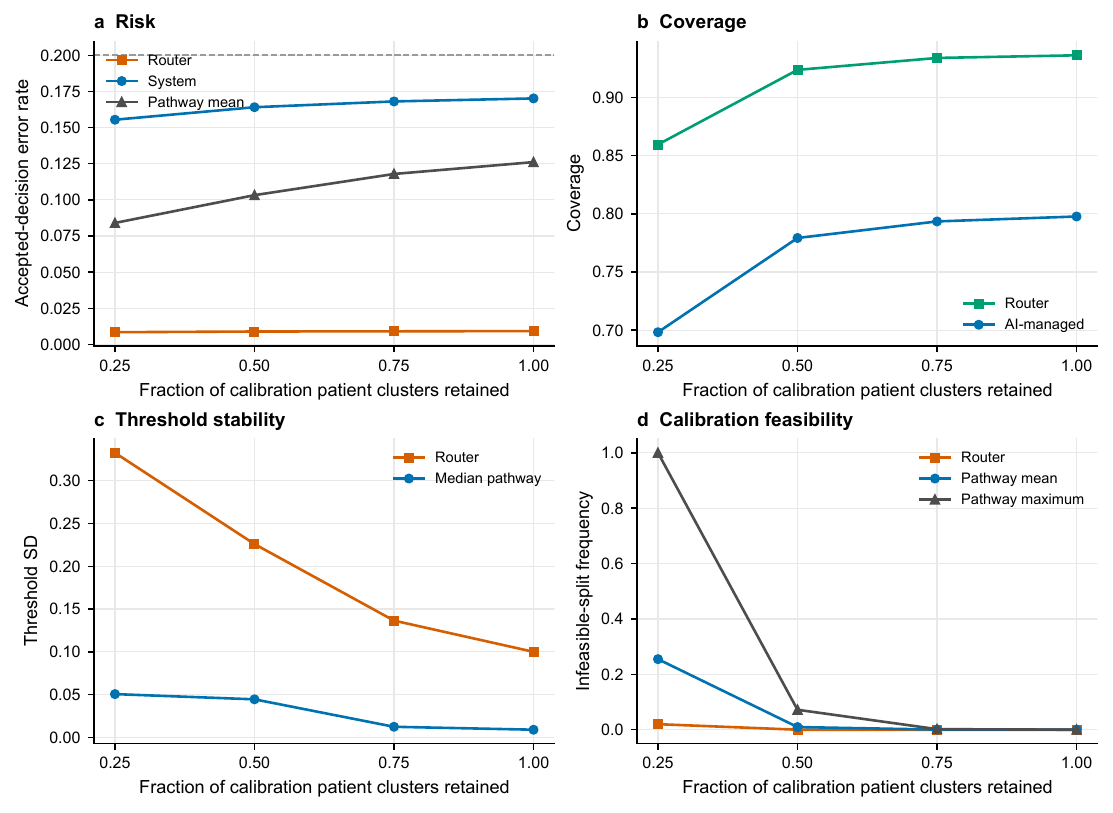}
\caption{\textbf{Sensitivity to retained calibration patient clusters under source-balanced sampling.} The specialist and router targets are \(\alpha=0.20\) and \(\beta=0.01\). \textbf{a}, Router, system and pathway-mean accepted-decision error. \textbf{b}, Router and system coverage. \textbf{c}, Router and median pathway threshold standard deviation across partitions. \textbf{d}, Router, pathway-mean and maximum pathway infeasible-split frequencies. The horizontal axis is the retained fraction of calibration patient clusters, not the percentage of all observations allocated to calibration. Threshold standard deviation describes partition sensitivity, not bootstrap uncertainty.}
\label{fig:supp_calibration_size}
\end{figure}

The calibration-size experiment retains \(0.25\), \(0.50\), \(0.75\) and \(1.00\) of calibration patient clusters. System error changes from \(0.155\) to \(0.170\) and coverage from \(0.698\) to \(0.798\), whereas pathway-mean risk increases as smaller pathways become estimable (Supplementary Fig.~\ref{fig:supp_calibration_size}a,b). Router and median pathway threshold variability decrease as more calibration clusters are retained (Supplementary Fig.~\ref{fig:supp_calibration_size}c). At 25\% of the calibration clusters, router infeasibility is \(0.020\), mean pathway infeasibility is \(0.255\), and one pathway is infeasible in every split; at the full allocation, router and pathway infeasibility are both zero (Supplementary Fig.~\ref{fig:supp_calibration_size}d). Feasibility is therefore adequate at the full allocation but remains an operational constraint when calibration evidence is reduced.

\clearpage
\subsection{Routed-stream comparability diagnostics}
\label{sec:supp_results_comparability}
\begin{figure}[!t]
\centering
\includegraphics[width=\linewidth]{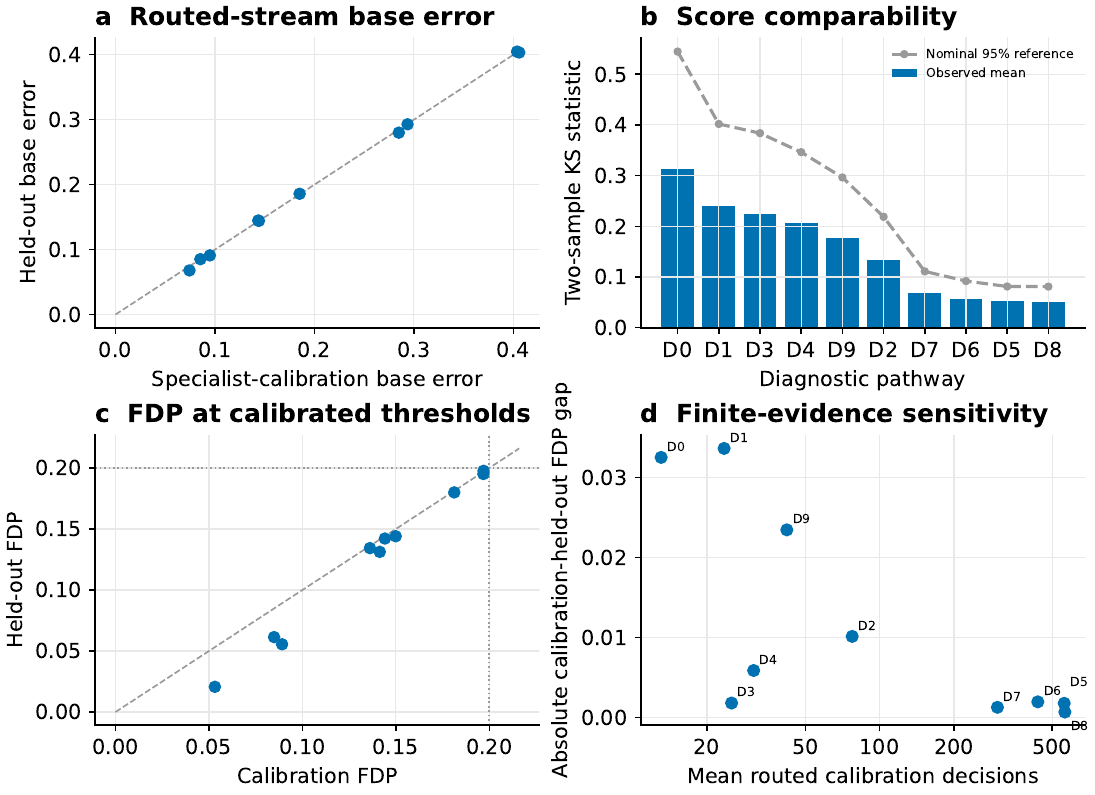}
\caption{\textbf{Routed-stream comparability at the primary operating point under source-balanced sampling.} The specialist and router targets are \(\alpha=0.20\) and \(\beta=0.01\). \textbf{a}, Base downstream error in specialist-calibration and held-out streams; the diagonal shows equality. \textbf{b}, Mean two-sample Kolmogorov--Smirnov (KS) statistic by pathway and the sample-size-dependent asymptotic 95\% reference. \textbf{c}, Calibration and held-out false-discovery proportions (FDPs) at calibrated thresholds; reference lines mark \(0.20\). \textbf{d}, Absolute calibration--held-out FDP gap versus mean routed calibration decisions, with D0--D9 following Supplementary Table~\ref{tab:per_disease_risk}. Agreement is descriptive and does not prove exchangeability.}
\label{fig:supp_routed_stream_comparability}
\end{figure}

We examine descriptive similarity of routed specialist-calibration and held-out streams without interpreting it as proof of exchangeability. Calibration and held-out base-error rates are close (Supplementary Fig.~\ref{fig:supp_routed_stream_comparability}a). Mean two-sample Kolmogorov--Smirnov (KS) statistics are below the plotted sample-size-dependent asymptotic 95\% reference in all ten pathways (Supplementary Fig.~\ref{fig:supp_routed_stream_comparability}b). The reference is \(1.3581\sqrt{(n+m)/(nm)}\) for calibration and held-out routed sample sizes \(n\) and \(m\); it is a descriptive null benchmark rather than a patient-cluster-adjusted hypothesis test.

At calibrated thresholds, calibration and held-out false-discovery proportions (FDPs), the observed erroneous fractions among accepted decisions, are broadly similar, but small pathways show appreciable sampling variability (Supplementary Fig.~\ref{fig:supp_routed_stream_comparability}c,d). These diagnostics characterize within-study comparability; they do not establish exchangeability, validate the calibration theorem under distribution shift, or demonstrate transportability.

\subsection{Scenario-based utility analysis}
\label{sec:supp_results_utility}
\begin{figure}[!t]
\centering
\includegraphics[width=\linewidth]{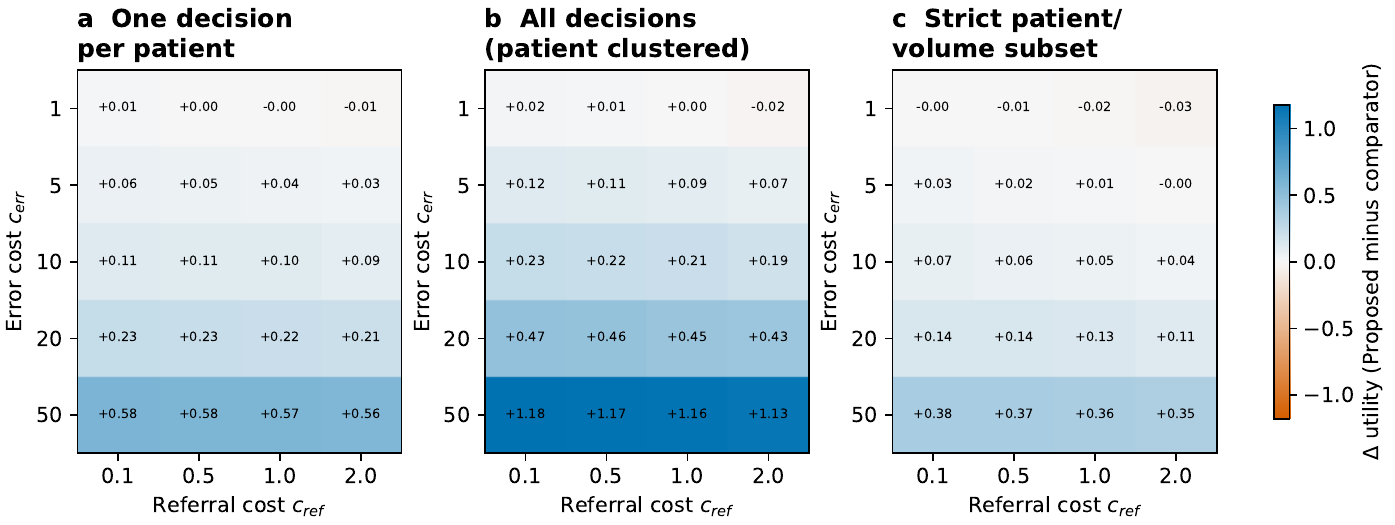}
\caption{\textbf{Illustrative utility differences across source-balanced analysis units.} Cells show normalized utility for Proposed LEC minus routed specialist-only rejection, with reward \(+1\) for a correct accepted decision and assumed penalties \(c_{\mathrm{err}}\) for an accepted error and \(c_{\mathrm{ref}}\) for referral. \textbf{a}, One decision per patient. \textbf{b}, All decisions with patient clustering. \textbf{c}, Strict patient/volume subset. The specialist and router targets are \(\alpha=0.20\) and \(\beta=0.01\). Displayed values are rounded utility differences, not absolute utility, cost-effectiveness or measured clinical benefit.}
\label{fig:supp_utility}
\end{figure}

The utility analysis reports Proposed LEC minus routed specialist-only utility under assumed rewards and penalties for the one-decision-per-patient, all-decision patient-clustered and strict patient/volume analyses, respectively (Supplementary Fig.~\ref{fig:supp_utility}a--c). The larger referral burden of Proposed LEC makes conclusions sensitive to the assumed relative costs of accepted errors and referral, especially in the source-balanced primary and strict-subset analyses. The broad coverage uncertainty further limits quantitative interpretation. These scenario calculations do not establish clinical benefit, cost-effectiveness or statistical superiority.
\clearpage
\section{Supplementary Methods}
\label{sec:supp_methods}

\subsection{Dataset sources, task construction and preprocessing}
\label{sec:supp_datasets}

Supplementary Table~\ref{tab:dataset_summary} lists ten datasets, one per pathway, across five modality groups. Pathology uses LungHist700 and BreakHis; computed tomography (CT) uses COVID\_CT, LDFC and ImageCHD; X-ray comprises chest radiography using ChestX\_ray14 and mammography using CBIS-DDSM; ultrasound uses BUS-BRA and PU2756; cardiac magnetic resonance imaging (MRI) uses ACDC. The frozen inference exports contain 129,834 dataset-defined diagnostic decisions from 36,935 patients. All 36,935 grouping identifiers are dataset-provided patient identifiers. Source-prefixed versions of the same identifiers link the router and routed-specialist exports and are unique across sources; this identifies non-overlapping identifier namespaces rather than independently proving the absence of biological overlap between datasets. The source tasks are: three-class lung histopathology for LungHist700; binary breast-tumour classification for BreakHis; binary COVID-19 CT classification for COVID\_CT; binary pulmonary-nodule malignancy for LDFC, with original class 0 mapped to benign and classes 1--2 to malignant; 16-label congenital-heart-disease classification for ImageCHD; 14-label thoracic-finding classification for ChestX\_ray14, with an empty label set denoting no finding; binary lesion malignancy for CBIS-DDSM; binary tumour classification for BUS-BRA and PU2756; and five-class cardiac diagnosis for ACDC (normal, previous myocardial infarction, dilated cardiomyopathy, hypertrophic cardiomyopathy and abnormal right ventricle).

The decision scope follows the source task: 112,811 image-scoped, 3,103 lesion-scoped, 308 nodule-scoped, 13,502 patient-scoped and 110 volume-scoped decisions. Within-patient labels can therefore differ in sources whose task is defined at the image, lesion or nodule level; the analysis does not overwrite or aggregate those labels. Patient splitting proceeds in two layers. A one-time, source-stratified split assigns 35\% of patients to adapter training, 5\% to adapter validation and 60\% to a fixed downstream pool. All records from a patient follow that patient, and the training and validation patients are never reconsidered for downstream roles. After the adapter has been selected and frozen, the downstream pool is repartitioned for each repeated LEC experiment: up to 1,850 eligible patients are sampled without replacement within each source independently of predictions, uncertainty scores and evaluation outcomes, and the sampled patients are assigned without overlap to \(C_R\), \(C_S\) and \(T\) at 0.30/0.30/0.40 while preserving source stratification. A patient can change downstream role between repetitions, but patient overlap is prohibited within a repetition. The nominal fractions relative to the complete cohort are therefore 18\%/18\%/24\%. Supplementary Table~\ref{tab:split_counts} reports the fixed development allocation and one reference downstream subdivision before source balancing. After the source-specific cap is applied to that fixed downstream pool, the source-balanced cohort contains 5,529 patients per partition: 1,659 in \(C_R\), 1,659 in \(C_S\) and 2,211 in \(T\) (Supplementary Table~\ref{tab:dataset_summary}). Integer assignments preserve these fixed aggregate role totals while keeping the three roles mutually exclusive within every source. The primary analysis samples one genuine decision uniformly per included patient after assignment. The all-decision sensitivity analysis retains every source-defined decision belonging to included patients and uses the patient identifier as the uncertainty cluster. The strict subset retains patient- and volume-scoped tasks. The cap changes source weights without equalizing every source. The resulting estimand describes this capped, source-balanced sample rather than the full cohort mixture or clinical prevalence.

Regular two-dimensional inputs are converted to red--green--blue (RGB) format. Digital Imaging and Communications in Medicine (DICOM) inputs are transformed using the modality and value-of-interest look-up tables when available, inverted for MONOCHROME1 presentation, and scaled between their first and 99th finite-intensity percentiles. For NIfTI specialist inputs, up to eight approximately equidistant slices are encoded and their representations averaged. UNI images are bicubically resized and centre-cropped to \(224\times224\) with ImageNet normalization; USFM images are bicubically resized to \(224\times224\) with the same normalization; DINOv2-large and RAD-DINO use the image processors saved with their checkpoints. CineMA receives the ACDC end-diastolic and end-systolic short-axis volumes after the official 1\(\times\)1\(\times\)10-mm resampling, left-ventricle-centred \(192\times192\) crop and intensity normalization; end-diastolic and end-systolic features are encoded separately and concatenated.

\subsection{Foundation models, adapter training and uncertainty scores}
\label{sec:supp_models}

\paragraph{Zero-shot router.}
The routing stage uses UniMed-CLIP~\citep{si-khattak2024unimed}, comprising a ViT-L/14 image encoder and a
BiomedBERT text encoder, without fine-tuning on the evaluation pathways.
Each of the \(K=10\) pathways is represented by one fixed natural-language prompt
describing its imaging modality and disease context. In pathway order, the prompts are ``a histopathology image of lung tissue'', ``a histopathology image of breast tissue'', ``an axial lung CT image showing pneumonia or COVID-19'', ``an axial lung CT image showing a pulmonary nodule'', ``a cardiac CT image showing congenital heart anatomy'', ``a frontal chest X-ray image'', ``a mammography image showing a breast lesion'', ``a breast ultrasound image showing a breast lesion'', ``a lung ultrasound image showing a pulmonary tumour'', and ``a cardiac cine MRI image''. Prompts are held fixed during calibration and evaluation.

For image embedding \(v_i\) and pathway-text embedding \(t_c\), both embeddings
are \(\ell_2\)-normalized and their inner product gives cosine similarity.
The router distribution is
\begin{equation}
\begin{aligned}
\tilde v_i &= \frac{v_i}{\|v_i\|_2},
&
\tilde t_c &= \frac{t_c}{\|t_c\|_2},\\
s_i(c) &= \kappa\,\tilde v_i^\top\tilde t_c,
&
p_i^R(c)
&=
\frac{\exp\{s_i(c)\}}
{\sum_{c'=1}^{K}\exp\{s_i(c')\}} .
\end{aligned}
\label{eq:supp_router_probs}
\end{equation}
where \(\kappa=\min\{\exp(\ell),100\}\) is the learned UniMed-CLIP logit scale \(\ell\) stored in the frozen checkpoint. Thus, the checkpoint logit scale acts as an inverse temperature; no additional temperature is fitted on the study data and no post-hoc probability calibration is applied. The routed pathway is
\[
\hat r_i=\arg\max_{c}p_i^R(c).
\]

\paragraph{Pathway-specific specialists.}
Each specialist consists of a frozen foundation-model encoder followed by a
pathway-specific trainable classification adapter.
UNI~\citep{si-chen2024uni} is used for the two pathology pathways, DINOv2-large~\citep{si-oquab2023dinov2} for the three CT pathways,
RAD-DINO~\citep{si-perezgarcia2025raddino} for the two X-ray pathways (chest radiography and mammography), USFM~\citep{si-jiao2024usfm} for the two ultrasound pathways, and
CineMA~\citep{si-fu2026cinema} for cardiac MRI.

\paragraph{Third-party checkpoint provenance.}
The foundation-model weights are not redistributed with the study code. The following immutable provider records identify the checkpoint files used by the frozen-inference implementation; SHA-256 values refer to the weight-file bytes, not to the repository tree. Repository and licence records were accessed on 10 November 2026.
\begingroup
\emergencystretch=2em
\expandafter\def\expandafter\UrlBreaks\expandafter{\UrlBreaks
\do\0\do\1\do\2\do\3\do\4\do\5\do\6\do\7\do\8\do\9\do\a\do\b\do\c\do\d\do\e\do\f\do\g\do\h\do\i\do\j\do\k\do\l\do\m\do\n\do\o\do\p\do\q\do\r\do\s\do\t\do\u\do\v\do\w\do\x\do\y\do\z\do\A\do\B\do\C\do\D\do\E\do\F\do\G\do\H\do\I\do\J\do\K\do\L\do\M\do\N\do\O\do\P\do\Q\do\R\do\S\do\T\do\U\do\V\do\W\do\X\do\Y\do\Z}
\begin{itemize}
\setlength{\itemsep}{2pt}
\setlength{\parskip}{0pt}
\item \textbf{UniMed-CLIP router:} official model repository \url{https://huggingface.co/UzairK/unimed_clip_vit_l14_base_text_encoder}; checkpoint \nolinkurl{unimed_clip_vit_l14_base_text_encoder.pt}; revision \nolinkurl{70daa9bfc4d4d9bc64f1b5f76db9f1c0e4850d85}; SHA-256 \nolinkurl{4d0d263203f2b17d2f06869877bd1910b24c260609f17a317feff0a6454d7159}; CC BY-NC 4.0. Its BiomedBERT text encoder is \url{https://huggingface.co/microsoft/BiomedNLP-BiomedBERT-base-uncased-abstract}, checkpoint \nolinkurl{pytorch_model.bin}, revision \nolinkurl{d673b8835373c6fa116d6d8006b33d48734e305d}, SHA-256 \nolinkurl{d513412d396cecec5f67936ac871b4aaf1178dfb5193776e790fd2b28bba240c}, under the MIT License.
\item \textbf{UNI:} official gated repository \url{https://huggingface.co/MahmoodLab/UNI}; checkpoint \nolinkurl{pytorch_model.bin}; revision \nolinkurl{b55a5ec6cade1a39edfe6534189a9b8ca7a022f0}; SHA-256 \nolinkurl{56ef09b44a25dc5c7eedc55551b3d47bcd17659a7a33837cf9abc9ec4e2ffb40}; CC BY-NC-ND 4.0, with individual registration and provider approval required.
\item \textbf{DINOv2-large:} official model repository \url{https://huggingface.co/facebook/dinov2-large}; checkpoint \nolinkurl{model.safetensors}; revision \nolinkurl{47b73eefe95e8d44ec3623f8890bd894b6ea2d6c}; SHA-256 \nolinkurl{399fba97a95f22c36834418bc69373364a99af3a1153da1c0fb31db567c92e23}; Apache 2.0.
\item \textbf{RAD-DINO:} official model repository \url{https://huggingface.co/microsoft/rad-dino}; checkpoint \nolinkurl{model.safetensors}; revision \nolinkurl{110cbc18d5133582e320b43d53bf5c44e410c936}; SHA-256 \nolinkurl{dbfb9f54459c38773505de64a6ab7807bdcb392610fe1e697166342e43fb91ae}; MIT License. The provider states that the model is for research and not for clinical practice.
\item \textbf{USFM:} official source repository \url{https://github.com/openmedlab/USFM} at commit \nolinkurl{960a1e1d30b9490e53e6e7cf1b4dd24425fffc67}; checkpoint \nolinkurl{USFM_latest.pth}, distributed by the provider as Google Drive file \nolinkurl{1KRwXZgYterH895Z8EpXpR1L1eSMMJo4q}; CC BY-NC 4.0. The provider does not publish a SHA-256 digest for this Google Drive object, and the weight file is not part of the submission workspace; consequently, its byte-level digest cannot be independently recovered from the archived materials.
\item \textbf{CineMA:} official model repository \url{https://huggingface.co/mathpluscode/CineMA}; checkpoint \nolinkurl{pretrained/cinema.safetensors}; revision \nolinkurl{b1251ee50423bceeca84c080782fc3bc7756dea6}; SHA-256 \nolinkurl{a841b7e9300d60ea8feb73e3a7d8c60ddedc1d1d49ec1049ebfcfa337c5d5590}; MIT License.
\end{itemize}
\endgroup

For pooled representation \(h_i^k\), adapter \(g_k\) produces logits
\(z_i^k=g_k(h_i^k)\). For the eight single-label tasks,
\begin{equation}
p_i^k(y)
=
\frac{\exp(z_{i,y}^k)}
{\sum_{y'\in\mathcal Y_k}\exp(z_{i,y'}^k)},
\qquad
\hat y_i^k
=
\arg\max_{y\in\mathcal Y_k}p_i^k(y).
\label{eq:supp_specialist_probs}
\end{equation}

For the two multi-label tasks, ImageCHD and ChestX\_ray14, probabilities are defined by
\[
p_{i,j}^k=\operatorname{sigmoid}(z_{i,j}^k).
\]
The per-label classification thresholds that convert these probabilities into a predicted label set are selected once on the fixed 5\% adapter-validation subset by maximizing per-label F1 over
\[
\{0.10,0.15,\ldots,0.90\}.
\]
The selected values are stored in the adapter checkpoint and are held fixed when routed-specialist predictions and correctness indicators are exported. They are not estimated from \(C_R\), \(C_S\) or \(T\), and they do not vary across the \(B=500\) downstream partitions. Correctness requires exact agreement between the resulting predicted label set and the reference label set. In each downstream partition, \(C_S\) calibrates only the distinct LEC uncertainty-acceptance threshold applied to the already frozen specialist score and correctness indicator.

Foundation encoders remain frozen. Each adapter is a residual bottleneck multilayer perceptron: layer normalization, a linear projection from encoder dimension to 256, Gaussian error linear unit activation, a linear projection back to encoder dimension, residual addition, and a layer-normalized linear classification head. The frozen-inference workflow uses dataset-provided patient identifiers and seed 20261019 for the one-time 35\%/5\%/60\% division into adapter training, adapter validation and the downstream pool, allocating integer counts by the largest-remainder rule. Multi-class adapters use class-weighted cross-entropy; multi-label adapters use binary cross-entropy with per-class positive weights. Training uses AdamW (learning rate \(10^{-3}\), weight decay \(10^{-4}\)), batch size 256 and at most 100 epochs. Model fitting is confined to the fixed 35\% adapter-training subset; early stopping and checkpoint selection use only the fixed 5\% adapter-validation subset. Patients in the 60\% downstream pool are not used to optimize or select adapter parameters.

Each adapter is trained once and is not retrained or tuned within the \(B=500\) repeated calibration--test partitions. After adapter selection, predictions and uncertainty scores are frozen before the downstream experiment. Adapter-training and adapter-validation patients are excluded from every \(C_R\), \(C_S\) and \(T\) partition. Within each repetition, only patients from the fixed downstream pool are newly assigned, without overlap, to router calibration \(C_R\), specialist calibration \(C_S\) and held-out evaluation \(T\) at 0.30/0.30/0.40. Repetition changes the downstream assignment and calibration thresholds, not the trained adapter or the frozen scores.

\paragraph{Exported uncertainty scores.}
The frozen inference exports provide \texttt{router\_uncertainty} for the router and \texttt{uncertainty} for the routed specialist. The calibration layer reads these scalar values directly and does not reconstruct probabilities or alter their scale. The router and multi-class specialist scores are Shannon entropies, while the multi-label specialist score is the sum of label-wise Bernoulli entropies:
\begin{equation}
u_i^R
=
-\sum_{c=1}^{K}p_i^R(c)\log p_i^R(c),
\qquad
u_{i,\mathrm{mc}}^k
=
-\sum_{y\in\mathcal Y_k}p_i^k(y)\log p_i^k(y).
\label{eq:supp_entropy}
\end{equation}
For a multi-label specialist with \(C_k\) labels,
\[
u_{i,\mathrm{ml}}^k=-\sum_{j=1}^{C_k}\left[
p_{i,j}^k\log p_{i,j}^k+
(1-p_{i,j}^k)\log(1-p_{i,j}^k)
\right].
\]
Natural logarithms are used.
Higher values indicate greater uncertainty.
Predictive entropy is used as an ordering statistic for selective acceptance rather
than as a calibrated probability of error.
Because uncertainty scales need not be comparable across models, the router and each
specialist are calibrated separately using their own score distributions.

All router parameters and prompts, specialist encoders and adapters, predictions and
uncertainty scores remain fixed throughout risk calibration and held-out evaluation. Public model access records are given in the cited model sources. The public RAD-DINO checkpoint was pretrained on NIH-CXR, which overlaps the ChestX-ray14 source evaluated here~\citep{si-perezgarcia2025raddino}. Patient-disjoint adapter development, calibration and testing therefore prevent downstream patient leakage but do not establish independence from foundation-model pretraining; the chest-radiography results should be interpreted as downstream adaptation and calibration of an in-domain pretrained encoder rather than external foundation-model generalization.

\subsection{Formal notation and two-stage decision rules}
\label{sec:supp_notation}

Each dataset-defined decision is represented by
\(Z_i=(x_i,r_i,y_i)\), where \(r_i\in\{1,\ldots,K\}\) is the reference pathway and
\(y_i\in\mathcal Y_{r_i}\) is its pathway-specific disease label.
\(Z_{n+1}\) denotes a generic future observation when defining population-level
guarantees. Here, marginal false discovery rate (mFDR) is the ratio of the expected number of accepted errors to the expected number of accepted decisions, equivalently the marginal error probability conditional on acceptance. Its probability and expectations include calibration-sample randomness and a future decision. Below, \(\widehat{\mathrm{mFDR}}\) denotes an empirical held-out error fraction; it is distinct from the population guarantee and does not give an individual-patient error probability.

Router correctness and error are
\begin{equation}
A_i^R
=
\mathbf{1}\{\hat r_i=r_i\},
\qquad
E_i^R
=
1-A_i^R
=
\mathbf{1}\{\hat r_i\neq r_i\}.
\label{eq:supp_router_error}
\end{equation}

For a record routed to pathway \(k\), specialist correctness and error are
\begin{equation}
\begin{aligned}
A_i^k
&=
\mathbf{1}\{r_i=k,\hat y_i^k=y_i\},\\
E_i^k
&=
1-A_i^k\\
&=
\mathbf{1}\{r_i\neq k\}
+
\mathbf{1}\{r_i=k,\hat y_i^k\neq y_i\}.
\end{aligned}
\label{eq:supp_specialist_error}
\end{equation}
The two error terms in Eq.~\eqref{eq:supp_specialist_error} are mutually exclusive:
an incorrectly routed sample is treated as a downstream error irrespective of the
class predicted by the wrong specialist, whereas a correctly routed sample is
erroneous only when its disease-specific prediction is incorrect.

For router threshold \(\lambda_R\) and specialist threshold \(\lambda_k\),
\begin{equation}
S_i^R(\lambda_R)
=
\mathbf{1}\{u_i^R\leq\lambda_R\},
\qquad
S_i^k(\lambda_k)
=
\mathbf{1}\{u_i^k\leq\lambda_k\}.
\label{eq:supp_acceptance_rules}
\end{equation}
A router rejection results in human routing review.
If the router accepts, the selected specialist is \(k_i=\hat r_i\); specialist
rejection results in human specialist review.

End-to-end AI acceptance is
\begin{equation}
S_i^{\mathrm{sys}}
=
S_i^R(\lambda_R)
S_i^{k_i}(\lambda_{k_i}),
\qquad
k_i=\hat r_i.
\label{eq:supp_system_acceptance}
\end{equation}
On an AI-managed decision,
\begin{equation}
E_i^{\mathrm{sys}}
=
E_i^{k_i},
\label{eq:supp_system_error}
\end{equation}
so system correctness requires both correct routing and correct downstream
classification.

The router uses target \(\beta\), while specialist \(k\) uses target \(\alpha_k\).
The primary run uses a common reporting and calibration target \(\alpha=0.20\), with a distinct threshold estimated for every pathway. The specialist-target sensitivity analysis likewise uses each displayed value of \(\alpha\) directly in the calibration constraint.
For a decision collection \(\mathcal A\), the router-accepted indices assigned to pathway \(k\) and the corresponding specialist stream are
\[
\begin{aligned}
I_k^{\mathrm{route}}(\mathcal A;\lambda_R)
&=\{i:Z_i\in\mathcal A,\ S_i^R(\lambda_R)=1,\ \hat r_i=k\},\\
D_k^{\mathrm{route}}(\mathcal A;\lambda_R)
&=\{Z_i:i\in I_k^{\mathrm{route}}(\mathcal A;\lambda_R)\}.
\end{aligned}
\]
Calibration proceeds sequentially:
\begin{equation}
C_R
\longrightarrow
\widehat\lambda_R
\longrightarrow
\left\{
D_k^{\mathrm{route}}
(C_S;\widehat\lambda_R)
\right\}_{k=1}^{K}
\longrightarrow
\left\{
\widehat\lambda_k
\right\}_{k=1}^{K}.
\label{eq:supp_calibration_order}
\end{equation}

\subsection{Linear expectation constraint calibration and infeasibility handling}
\label{sec:supp_lec}

This section states the LEC threshold-calibration rule used at each decision gate~\citep{si-wang2026lec}. Its application in this workflow is specified by the correctness indicators in Eqs.~\eqref{eq:supp_router_error}–\eqref{eq:supp_specialist_error} and the router-induced populations in Eq.~\eqref{eq:supp_calibration_order}; the generic finite-sample correction is unchanged.

\paragraph{Generic calibration rule.}
Consider calibration observations
\(\{(u_i,A_i)\}_{i=1}^{n}\), with
\(A_i\in\{0,1\}\), nested acceptance
\(S_i(\lambda)=\mathbf{1}\{u_i\leq\lambda\}\), and target risk
\(\gamma\in(0,1)\).
The linear expectation constraints (LEC) framework~\citep{si-wang2026lec} uses the loss
\begin{equation}
l_i(\lambda;\gamma)
=
S_i(\lambda)(1-A_i-\gamma)
=
\mathbf{1}\{A_i=0,u_i\leq\lambda\}
-
\gamma\mathbf{1}\{u_i\leq\lambda\}.
\label{eq:supp_lec_loss}
\end{equation}
Writing \(E_i=1-A_i\),
\begin{equation}
\mathbb E[l_i(\lambda;\gamma)]
=
\mathbb E[S_i(\lambda)]
\left[
\Pr(E_i=1\mid S_i(\lambda)=1)-\gamma
\right].
\label{eq:supp_lec_identity}
\end{equation}
Hence, whenever the acceptance probability is non-zero,
\(\mathbb E[l_i(\lambda;\gamma)]\leq0\) is equivalent to accepted-case risk no
greater than \(\gamma\).

For candidate thresholds \(\Lambda\), define
\begin{equation}
N_{\mathrm{acc}}(\lambda)
=
\sum_{i=1}^{n}\mathbf{1}\{u_i\leq\lambda\},
\qquad
N_{\mathrm{err}}(\lambda)
=
\sum_{i=1}^{n}\mathbf{1}\{A_i=0,u_i\leq\lambda\}.
\label{eq:supp_lec_counts}
\end{equation}
The finite-sample corrected feasible set is
\begin{equation}
\mathcal F(\gamma)
=
\left\{
\lambda\in\Lambda:
N_{\mathrm{err}}(\lambda)+1
\leq
\gamma N_{\mathrm{acc}}(\lambda)
\right\},
\label{eq:supp_feasible_set}
\end{equation}
and the calibrated threshold is
\begin{equation}
\widehat\lambda(\gamma)
=
\max\mathcal F(\gamma),
\qquad
\mathcal F(\gamma)\neq\varnothing.
\label{eq:supp_lec_threshold}
\end{equation}
Equation~\eqref{eq:supp_feasible_set} is equivalent to
\(\sum_i l_i(\lambda;\gamma)\leq-1\).
The procedure therefore selects the largest nested acceptance set satisfying the
finite-sample corrected constraint. The non-strict score inequality accepts equal-score decisions together.

Even with zero accepted calibration errors, feasibility requires
\begin{equation}
N_{\mathrm{acc}}(\lambda)
\geq
\frac{1}{\gamma},
\label{eq:supp_min_evidence}
\end{equation}
illustrating why small routed calibration streams can become infeasible at stringent
risk levels.

\paragraph{Router and specialist calibration.}
For the router,
\(u_i=u_i^R\), \(A_i=A_i^R\), and \(\gamma=\beta\), giving
\begin{equation}
\widehat\lambda_R
=
\max
\left\{
\lambda\in\Lambda_R:
\sum_{i\in C_R}
S_i^R(\lambda)(1-A_i^R-\beta)
\leq-1
\right\}.
\label{eq:supp_router_threshold}
\end{equation}

After \(\widehat\lambda_R\) is fixed, specialist \(k\) is calibrated on
\(D_k^{\mathrm{route}}(C_S;\widehat\lambda_R)\), with
\(u_i=u_i^k\), \(A_i=A_i^k\), and \(\gamma=\alpha_k\):
\begin{equation}
\widehat\lambda_k
=
\max
\left\{
\lambda\in\Lambda_k:
\sum_{i\in
I_k^{\mathrm{route}}(C_S;\widehat\lambda_R)}
S_i^k(\lambda)(1-A_i^k-\alpha_k)
\leq-1
\right\}.
\label{eq:supp_specialist_threshold}
\end{equation}
Because \(A_i^k=0\) for \(r_i\neq k\), incorrectly routed observations remain
errors during specialist calibration.

\paragraph{Infeasibility and recalibration.}
If \(\mathcal F(\gamma)=\varnothing\), or if a specialist routed calibration stream
is empty, the corresponding calibration problem is declared infeasible.
The resulting acceptance region is empty and all records reaching that decision point
are referred for human review.
Accepted-case risk is then undefined rather than assigned a value of zero.

Because the specialist streams in Eq.~\eqref{eq:supp_calibration_order} depend on
\(\widehat\lambda_R\), changing \(\beta\) requires recalibrating the router,
reconstructing all routed specialist calibration streams, and recalibrating all
specialists.
Changing only \(\alpha_k\) while holding \(\widehat\lambda_R\) fixed leaves the
routed population unchanged but requires a new specialist threshold.

\subsection{Routed-stream validity and end-to-end guarantee}
\label{sec:supp_validity}

The argument separates the inherited LEC calibration result from its application to the present routing-aware workflow. We first state the marginal loss condition, then condition specialist calibration on the fixed upstream router and combine the mutually exclusive pathway-acceptance events. The LEC validity conditions and the stated sampling assumptions remain in force throughout.

\paragraph{Generic marginal validity.}
Consider exchangeable calibration observations
\(\{(u_i,A_i)\}_{i=1}^{n}\) and a generic future observation
\((u_{n+1},A_{n+1})\).
The following argument invokes the published LEC threshold-selection result~\citep{si-wang2026lec} under its stated conditions. Exchangeability alone does not derive the threshold-selection result; the statements below are conditional on its applicability to the candidate search and score transformations. In particular, the required marginal loss condition is
\begin{equation}
\mathbb E
\left[
l_{n+1}
\bigl(\widehat\lambda(\gamma);\gamma\bigr)
\right]
\leq0.
\label{eq:supp_generic_validity}
\end{equation}
Equivalently,
\begin{equation}
\mathbb E
\left[
\mathbf{1}
\left\{
A_{n+1}=0,\,
u_{n+1}\leq\widehat\lambda(\gamma)
\right\}
\right]
\leq
\gamma
\mathbb E
\left[
\mathbf{1}
\left\{
u_{n+1}\leq\widehat\lambda(\gamma)
\right\}
\right].
\label{eq:supp_generic_expectation_bound}
\end{equation}
Whenever the marginal acceptance probability is non-zero,
Eq.~\eqref{eq:supp_generic_expectation_bound} implies
\begin{equation}
\Pr
\left(
A_{n+1}=0
\mid
u_{n+1}\leq\widehat\lambda(\gamma)
\right)
\leq\gamma.
\label{eq:supp_generic_risk_bound}
\end{equation}
The guarantee is marginal over both calibration-sample randomness and a future
observation; it is not a simultaneous high-probability statement for every realized
split.

For the router, substituting
\((u_i,A_i,\gamma)=(u_i^R,A_i^R,\beta)\) yields
\[
\mathrm{mFDR}_R(\widehat\lambda_R)\leq\beta.
\]

\paragraph{Routed-stream exchangeability.}
Specialist calibration operates on a population generated by the calibrated router.
For pathway \(k\), define the routing event
\begin{equation}
G_k(\widehat\lambda_R)
=
\left\{
S^R(\widehat\lambda_R)=1,\,
\hat r=k
\right\}.
\label{eq:supp_routing_event}
\end{equation}
The relevant validity condition is joint exchangeability of calibration losses and a future operational loss conditional on the fixed router. The following equality expresses distribution matching, which alone is not sufficient to establish that joint condition:
\begin{equation}
\mathcal L
\left(
u^k,A^k
\mid
G_k(\widehat\lambda_R),
\widehat\lambda_R
\right)_{C_S}
=
\mathcal L
\left(
u^k,A^k
\mid
G_k(\widehat\lambda_R),
\widehat\lambda_R
\right)_{\mathrm{future}}.
\label{eq:supp_routed_exchangeability}
\end{equation}

A sufficient condition is that \(C_S\) and future inference records are exchangeable
before routing and are independent of \(C_R\).
Conditional on \(C_R\) and \(\widehat\lambda_R\), the routing rule and all model
components are fixed; applying the same rule to both populations then induces the
corresponding routed streams.
Although the number of records routed to pathway \(k\) is random, conditional on a
realized non-zero routed calibration size the observations remain exchangeable with a
generic future record from that routed stream.

\paragraph{Pathway-specific and end-to-end guarantees.}
Define pathway-specific end-to-end acceptance by
\begin{equation}
S_{n+1}^{\mathrm{sys},k}
=
\mathbf{1}
\left\{
S_{n+1}^R(\widehat\lambda_R)=1,\,
\hat r_{n+1}=k,\,
S_{n+1}^k(\widehat\lambda_k)=1
\right\}.
\label{eq:supp_pathway_acceptance}
\end{equation}
Under the conditional joint-exchangeability assumptions above and a valid application of the LEC selection rule in Eq.~\eqref{eq:supp_generic_validity}, specialist calibration gives
\begin{equation}
\mathbb E
\left[
S_{n+1}^{\mathrm{sys},k}E_{n+1}^k
\right]
\leq
\alpha_k
\mathbb E
\left[
S_{n+1}^{\mathrm{sys},k}
\right],
\label{eq:supp_pathway_guarantee}
\end{equation}
and hence
\[
\mathrm{mFDR}_k
(\widehat\lambda_k;\widehat\lambda_R)
\leq\alpha_k
\]
whenever the pathway has non-zero marginal acceptance probability.

The pathway-specific acceptance events are mutually exclusive and jointly constitute
end-to-end AI acceptance.
Summing Eq.~\eqref{eq:supp_pathway_guarantee} across pathways therefore gives
\begin{equation}
\begin{aligned}
\mathrm{mFDR}_{\mathrm{sys}}
&=
\frac{
\sum_{k=1}^{K}
\mathbb E[
S_{n+1}^{\mathrm{sys},k}E_{n+1}^k]
}{
\sum_{k=1}^{K}
\mathbb E[
S_{n+1}^{\mathrm{sys},k}]
}\\
&\leq
\frac{
\sum_{k=1}^{K}
\alpha_k
\mathbb E[
S_{n+1}^{\mathrm{sys},k}]
}{
\sum_{k=1}^{K}
\mathbb E[
S_{n+1}^{\mathrm{sys},k}]
}
\leq
\max_k\alpha_k.
\end{aligned}
\label{eq:supp_end_to_end_bound}
\end{equation}
For a common target \(\alpha_k=\alpha\),
Eq.~\eqref{eq:supp_end_to_end_bound} reduces to
\[
\mathrm{mFDR}_{\mathrm{sys}}\leq\alpha.
\]

The router target \(\beta\) does not enter this bound additively because accepted
routing errors are already included in \(E_i^k\).
Instead, \(\beta\) separately controls accepted routing errors and determines the
composition of the downstream streams.
An infeasible pathway accepts no AI decisions and therefore contributes to neither
the numerator nor denominator of Eq.~\eqref{eq:supp_end_to_end_bound}.

These guarantees require exchangeability at the unit entering each calibration loss. Patient-disjoint partitioning prevents entity overlap but does not by itself establish exchangeability. In the primary analysis, one genuine decision is sampled per included dataset-identified patient, giving those patients equal weight; for record-scoped labels, this remains a patient-balanced decision estimand rather than an aggregated patient outcome. In all-decision analyses, exchangeable patient clusters and exchangeable records are different assumptions, and unequal cluster sizes change the target weighting. No new cluster-level extension of the LEC theorem is derived here.
They do not establish robustness to temporal, institutional, acquisition-protocol or
population shift and should not be interpreted as independent patient-level
guarantees.
The empirical diagnostics in Supplementary
Methods~\ref{sec:supp_diagnostics} assess within-study routed-stream comparability
but do not prove exchangeability.

\subsection{Complete evaluation metrics and error decomposition}
\label{sec:supp_metrics}

For partition \(b\), let \(T^{(b)}\) be the held-out test set and
\(n_{\mathrm{test}}^{(b)}=|T^{(b)}|\).
Unless otherwise stated, estimates pool numerators and denominators over all
\(B=500\) partitions before taking their ratio.

For pathway \(k\), define the routed held-out set
\begin{equation}
I_k^{(b)}
=
\left\{
j:
S_{R,j}^{(b)}=1,\,
\hat r_j^{(b)}=k
\right\}.
\label{eq:supp_test_routed_set}
\end{equation}
and the complete predicted-pathway assignment set
\[
J_k^{(b)}=\{j:\hat r_j^{(b)}=k\}.
\]

\paragraph{Accepted-case risk.}
Router risk is
\begin{equation}
\widehat{\mathrm{mFDR}}_R
=
\frac{
\sum_b\sum_j
S_{R,j}^{(b)}E_{R,j}^{(b)}
}{
\sum_b\sum_j
S_{R,j}^{(b)}
}.
\label{eq:supp_empirical_router_risk}
\end{equation}
Pathway-specific specialist risk is
\begin{equation}
\widehat{\mathrm{mFDR}}_k
=
\frac{
\sum_b\sum_{j\in I_k^{(b)}}
S_{k,j}^{(b)}E_{k,j}^{(b)}
}{
\sum_b\sum_{j\in I_k^{(b)}}
S_{k,j}^{(b)}
},
\label{eq:supp_empirical_specialist_risk}
\end{equation}
whenever the denominator is non-zero.

Let
\(\mathcal K_{\mathrm{acc}}\) denote pathways with estimable specialist risk.
The macro- and worst-pathway summaries are
\begin{equation}
\widehat{\mathrm{mFDR}}_{\mathrm{spec}}^{\mathrm{macro}}
=
\frac{1}{|\mathcal K_{\mathrm{acc}}|}
\sum_{k\in\mathcal K_{\mathrm{acc}}}
\widehat{\mathrm{mFDR}}_k,
\qquad
\widehat{\mathrm{mFDR}}_{\mathrm{spec}}^{\mathrm{worst}}
=
\max_{k\in\mathcal K_{\mathrm{acc}}}
\widehat{\mathrm{mFDR}}_k.
\label{eq:supp_macro_worst}
\end{equation}

With
\(S_{\mathrm{sys},j}^{(b)}
=
S_{R,j}^{(b)}S_{k_j,j}^{(b)}\)
and \(k_j=\hat r_j^{(b)}\), pooled system risk is
\begin{equation}
\widehat{\mathrm{mFDR}}_{\mathrm{sys}}
=
\frac{
\sum_b\sum_j
S_{\mathrm{sys},j}^{(b)}
E_{\mathrm{sys},j}^{(b)}
}{
\sum_b\sum_j
S_{\mathrm{sys},j}^{(b)}
}.
\label{eq:supp_empirical_system_risk}
\end{equation}
Under the present definitions, this equals the micro-averaged specialist risk because
the pathway-specific accepted streams partition the system-accepted decisions.

\paragraph{Coverage and referral.}
The pathway table distinguishes predicted-pathway end-to-end retention among all decisions assigned to predicted pathway \(k\) from conditional specialist retention among router-accepted decisions. The former uses \(J_k^{(b)}\) and the latter uses \(I_k^{(b)}\); neither denominator uses the reference-pathway population, so neither quantity is a reference-pathway recall or patient-level disease-coverage measure.
Let
\(N_{\mathrm{test}}=\sum_b n_{\mathrm{test}}^{(b)}\).
The principal coverage measures are
\begin{equation}
\begin{aligned}
\widehat{\mathrm{Cov}}_R
&=
\frac{\sum_b\sum_jS_{R,j}^{(b)}}{N_{\mathrm{test}}},\\
\widehat{\mathrm{Cov}}_{k}^{\mathrm{end}}
&=
\frac{
\sum_b\sum_{j\in I_k^{(b)}}S_{k,j}^{(b)}
}{
\sum_b|J_k^{(b)}|
},\\
\widehat{\mathrm{Cov}}_{k\mid R}
&=
\frac{
\sum_b\sum_{j\in I_k^{(b)}}S_{k,j}^{(b)}
}{
\sum_b|I_k^{(b)}|
},\\
\widehat{\mathrm{Cov}}_{\mathrm{sys}}
&=
\frac{
\sum_b\sum_jS_{\mathrm{sys},j}^{(b)}
}{
N_{\mathrm{test}}
}.
\end{aligned}
\label{eq:supp_coverage}
\end{equation}
Total referral is
\[
\widehat{\mathrm{Ref}}_{\mathrm{sys}}
=
1-\widehat{\mathrm{Cov}}_{\mathrm{sys}},
\]
and is decomposed into
\begin{equation}
\begin{aligned}
\widehat{\mathrm{Ref}}_R
&=
\frac{
\sum_b\sum_j(1-S_{R,j}^{(b)})
}{
N_{\mathrm{test}}
},\\
\widehat{\mathrm{Ref}}_{\mathrm{spec}}
&=
\frac{
\sum_b\sum_j
S_{R,j}^{(b)}(1-S_{k_j,j}^{(b)})
}{
N_{\mathrm{test}}
},
\end{aligned}
\qquad
\widehat{\mathrm{Ref}}_{\mathrm{sys}}
=
\widehat{\mathrm{Ref}}_R
+
\widehat{\mathrm{Ref}}_{\mathrm{spec}}.
\label{eq:supp_referral}
\end{equation}

\paragraph{Routing contamination.}
The wrong-route fraction before specialist rejection and residual contamination
among accepted specialist decisions are
\begin{equation}
\begin{aligned}
\widehat\rho_k^{\mathrm{route}}
&=
\frac{
\sum_b\sum_{j\in I_k^{(b)}}
\mathbf{1}\{r_j^{(b)}\neq k\}
}{
\sum_b|I_k^{(b)}|
},\\
\widehat\rho_k^{\mathrm{acc}}
&=
\frac{
\sum_b\sum_{j\in I_k^{(b)}}
S_{k,j}^{(b)}
\mathbf{1}\{r_j^{(b)}\neq k\}
}{
\sum_b\sum_{j\in I_k^{(b)}}
S_{k,j}^{(b)}
}.
\end{aligned}
\label{eq:supp_contamination}
\end{equation}

The fraction of wrong-routed records subsequently referred by specialist \(k\) is
\begin{equation}
\widehat{\mathrm{Ref}}_k^{\mathrm{wrong}}
=
\frac{
\sum_b\sum_{j\in I_k^{(b)}}
\mathbf{1}\{r_j^{(b)}\neq k\}
(1-S_{k,j}^{(b)})
}{
\sum_b\sum_{j\in I_k^{(b)}}
\mathbf{1}\{r_j^{(b)}\neq k\}
}.
\label{eq:supp_wrong_route_referral}
\end{equation}

\paragraph{Accepted-error decomposition.}
Accepted downstream errors are decomposed as
\begin{equation}
\begin{aligned}
N_k^{\mathrm{route\text{-}err}}
&=
\sum_b\sum_{j\in I_k^{(b)}}
S_{k,j}^{(b)}
\mathbf{1}\{r_j^{(b)}\neq k\},\\
N_k^{\mathrm{diag\text{-}err}}
&=
\sum_b\sum_{j\in I_k^{(b)}}
S_{k,j}^{(b)}
\mathbf{1}\{
r_j^{(b)}=k,\,
\hat y_{k,j}^{(b)}\neq y_j^{(b)}
\},
\end{aligned}
\label{eq:supp_error_counts}
\end{equation}
with
\(N_k^{\mathrm{err}}
=
N_k^{\mathrm{route\text{-}err}}
+
N_k^{\mathrm{diag\text{-}err}}\).
When \(N_k^{\mathrm{err}}>0\),
\begin{equation}
q_k^{\mathrm{route\text{-}err}}
=
\frac{N_k^{\mathrm{route\text{-}err}}}{N_k^{\mathrm{err}}},
\qquad
q_k^{\mathrm{diag\text{-}err}}
=
\frac{N_k^{\mathrm{diag\text{-}err}}}{N_k^{\mathrm{err}}}.
\label{eq:supp_error_fractions}
\end{equation}

For a common target \(\alpha\), empirical pathway-level target attainment is
\begin{equation}
K_{\mathrm{meet}}(\alpha)
=
\sum_{k=1}^{K}
\mathbf{1}
\left\{
\widehat{\mathrm{mFDR}}_k
\text{ is estimable and }
\widehat{\mathrm{mFDR}}_k\leq\alpha
\right\}.
\label{eq:supp_kmeet}
\end{equation}
This is a descriptive empirical summary rather than a simultaneous guarantee.
Any metric with a zero denominator is reported as not estimable.

\subsection{Comparator systems and sensitivity analyses}
\label{sec:supp_comparators}

All workflow comparisons use the same frozen models, predictions, uncertainty scores,
random partitions and held-out records and differ only in their rejection or
calibration rules.
The primary comparison uses
\(\alpha=0.20\) and \(\beta=0.01\).

\paragraph{Comparator systems.}
\textit{Full automation} applies no rejection at either stage.
\textit{Router-only rejection} calibrates the router at \(\beta\) but applies no
specialist rejection.
\textit{Routed specialist-only rejection} accepts every router assignment and recalibrates
each specialist on the unfiltered stream produced by that router, retaining misrouted
records as downstream errors.
\textit{Shared-threshold calibration} uses the same calibrated router and operational
routed calibration data as the proposed system but pools specialist uncertainty scores
and calibrates one common specialist threshold.
\textit{Oracle-clean calibration} uses the same calibrated router but removes
records with \(r_i\neq k\) from specialist calibration while evaluating the resulting
thresholds on the complete contaminated held-out routed streams.
The proposed workflow uses both router rejection and pathway-specific specialist
calibration on the operational routed populations.

Under the corresponding exchangeability assumptions, router-only rejection carries
a router-level guarantee; routed specialist-only rejection carries specialist and
system-level guarantees on its unfiltered routed streams; the shared-threshold
construction provides pooled rather than pathway-specific control; oracle-clean
calibration does not inherit a guarantee on the contaminated operational stream; and
the proposed procedure provides router-, pathway- and system-level guarantees.

\paragraph{Router-risk sensitivity.}
The router-target grid is
\[
\{0.005,0.01,0.02,0.025,0.03,0.04,0.05,0.10,0.15,0.20\},
\]
with specialist reporting and calibration target \(\alpha=0.20\).
For every \(\beta\), the router is recalibrated, all specialist calibration streams
are reconstructed from \(C_S\), and all specialist thresholds are recalibrated.
We report router and system risk, coverage, stage-specific referral and routing
contamination, and compare the proposed workflow with routed specialist-only rejection.

\paragraph{Specialist-risk sensitivity.}
The specialist target grid is
\[
\{0.01,0.02,0.05,0.10,0.15,0.20,0.40,0.80\}.
\]
The reporting and calibration targets are identical at every point, and the router uses \(\beta=0.01\).
The calibrated router and routed specialist populations remain fixed, while a new
threshold is calibrated separately for each specialist at every \(\alpha\).
Outcomes include system and pathway-specific risk, macro- and worst-pathway risk,
coverage, referral, \(K_{\mathrm{meet}}\), and calibration feasibility.

\paragraph{Calibration-size sensitivity.}
The calibration-size analysis retains fractions \(\{0.25,0.50,0.75,1.00\}\) of the patient clusters assigned to calibration. The full two-stage procedure is rerun at each fraction with \(\alpha=0.20\) and \(\beta=0.01\); unused calibration clusters do not enter threshold fitting. Risk, coverage, threshold standard deviation and infeasibility are descriptive sensitivity outcomes.

\paragraph{Scenario-based utility.}
Let \(N_{\mathrm{AI,correct}}\), \(N_{\mathrm{AI,error}}\), and
\(N_{\mathrm{human}}\) denote pooled correct AI-managed, erroneous AI-managed and
human-referred decisions.
We define
\begin{equation}
\widehat U(c_{\mathrm{err}},c_{\mathrm{ref}})
=
\frac{
N_{\mathrm{AI,correct}}
-
c_{\mathrm{err}}N_{\mathrm{AI,error}}
-
c_{\mathrm{ref}}N_{\mathrm{human}}
}{
N_{\mathrm{test}}
}.
\label{eq:supp_utility}
\end{equation}
At the primary operating point, we evaluate
\(c_{\mathrm{err}}\in\{1,5,10,20,50\}\) and
\(c_{\mathrm{ref}}\in\{0.1,0.5,1.0,2.0\}\).
Supplementary Fig.~\ref{fig:supp_utility} reports \(\Delta\widehat U=\widehat U_{\mathrm{proposed}}-\widehat U_{\mathrm{specialist-only}}\) separately for the three analysis units, rather than absolute utility. These quantities are illustrative relative costs and are not estimates of clinical
utility, monetary cost, cost-effectiveness or patient benefit.

\subsection{Routed-stream comparability diagnostics}
\label{sec:supp_diagnostics}

Exchangeability is not directly testable from finite data.
We therefore examine three descriptive aspects of comparability between the routed
specialist calibration and held-out streams: downstream base error, specialist
uncertainty distributions and post-selection error.

For partition \(b\) and pathway \(k\), define
\[
I_{\mathrm{cal},k}^{(b)}
=
I_k^{\mathrm{route}}
(C_S^{(b)};\widehat\lambda_R^{(b)}),
\qquad
I_{\mathrm{test},k}^{(b)}
=
I_k^{\mathrm{route}}
(T^{(b)};\widehat\lambda_R^{(b)}).
\]

\paragraph{Base error.}
The pooled pre-rejection downstream errors are
\begin{equation}
\begin{aligned}
\widehat e_{\mathrm{cal},k}^{\mathrm{base}}
&=
\frac{
\sum_b\sum_{i\in I_{\mathrm{cal},k}^{(b)}}E_{k,i}^{(b)}
}{
\sum_b|I_{\mathrm{cal},k}^{(b)}|
},\\
\widehat e_{\mathrm{test},k}^{\mathrm{base}}
&=
\frac{
\sum_b\sum_{j\in I_{\mathrm{test},k}^{(b)}}E_{k,j}^{(b)}
}{
\sum_b|I_{\mathrm{test},k}^{(b)}|
}.
\end{aligned}
\label{eq:supp_base_error}
\end{equation}

\paragraph{Uncertainty-score distribution.}
Let
\(\widehat F_{\mathrm{cal},k}\) and
\(\widehat F_{\mathrm{test},k}\)
denote the empirical cumulative distribution functions (CDFs) of specialist entropy in the two routed streams.
The two-sample Kolmogorov--Smirnov statistic is
\begin{equation}
D_k^{\mathrm{KS}}
=
\sup_u
\left|
\widehat F_{\mathrm{cal},k}(u)
-
\widehat F_{\mathrm{test},k}(u)
\right|.
\label{eq:supp_ks}
\end{equation}
For routed calibration and held-out sample sizes \(n\) and \(m\), the plotted nominal 95\% reference is the standard asymptotic two-sample value
\[
D_{0.95}=1.3581\sqrt{\frac{n+m}{nm}}.
\]
The observed statistic and reference are first computed within each partition and then averaged for display. The reference is not adjusted for patient clustering and no formal distributional-test conclusion is drawn from it. This analysis is descriptive rather than a test establishing exchangeability.

\paragraph{Post-selection error.}
The empirical false-discovery proportion (FDP) is the erroneous fraction among accepted decisions. At the specialist threshold calibrated in each partition,
\begin{equation}
\begin{aligned}
\widehat{\mathrm{FDP}}_{\mathrm{cal},k}
&=
\frac{
\sum_b\sum_{i\in I_{\mathrm{cal},k}^{(b)}}
S_{k,i}^{(b)}E_{k,i}^{(b)}
}{
\sum_b\sum_{i\in I_{\mathrm{cal},k}^{(b)}}S_{k,i}^{(b)}
},\\
\widehat{\mathrm{FDP}}_{\mathrm{test},k}
&=
\frac{
\sum_b\sum_{j\in I_{\mathrm{test},k}^{(b)}}
S_{k,j}^{(b)}E_{k,j}^{(b)}
}{
\sum_b\sum_{j\in I_{\mathrm{test},k}^{(b)}}S_{k,j}^{(b)}
}.
\end{aligned}
\label{eq:supp_fdp_comparison}
\end{equation}
At the primary operating point, Supplementary Fig.~\ref{fig:supp_routed_stream_comparability}d reports
\begin{equation}
G_k
:=
\left|
\widehat{\mathrm{FDP}}_{\mathrm{test},k}
-
\widehat{\mathrm{FDP}}_{\mathrm{cal},k}
\right|,
\qquad
\bar n_{\mathrm{cal},k}
:=
\frac{1}{B}\sum_{b=1}^{B}|I_{\mathrm{cal},k}^{(b)}|,
\label{eq:supp_fdp_size_gap}
\end{equation}
that is, the absolute calibration--held-out FDP gap against the mean number of routed specialist-calibration decisions.
Pathways with zero accepted decisions in either stream are excluded from the
corresponding conditional comparison.

Agreement across the three diagnostics provides empirical evidence of within-study
calibration--held-out similarity in quantities relevant to specialist calibration.
These diagnostics do not prove exchangeability and do not establish robustness to
temporal, institutional, acquisition-protocol or population shifts.
Patient-disjoint partitioning does not turn these diagnostics into a proof of cluster-level or record-level exchangeability.

\subsection{Additional statistical and reproducibility details}
\label{sec:supp_statistics}

The one-time adapter-development split uses seed 20261019 and remains fixed throughout the study. After adapter selection, the complete source-balanced calibration--test procedure is repeated across \(B=500\) source-dataset-stratified patient-disjoint partitions of the remaining downstream pool using experiment seed 20260929. Within each source and repetition, source balancing and the 30/30/40 router-calibration/specialist-calibration/evaluation role assignment are performed without inspecting labels, scores or outcomes. Thus, training and validation membership never changes, whereas \(C_R^{(b)}\), \(C_S^{(b)}\) and \(T^{(b)}\) are newly constructed for partition \(b\).
Within every partition, the router is calibrated on \(C_R^{(b)}\), routed specialist
streams are constructed from \(C_S^{(b)}\), and all specialist thresholds and
feasibility decisions are fixed before evaluating \(T^{(b)}\).
Model predictions and uncertainty scores remain unchanged across partitions.

Unless otherwise stated, empirical quantities are pooled using the generic
ratio-of-aggregated-counts estimator
\begin{equation}
\widehat\theta_{\mathrm{pool}}
=
\frac{\sum_{b=1}^{B}N_b}
{\sum_{b=1}^{B}D_b},
\label{eq:supp_pooled_estimator}
\end{equation}
provided that the aggregated denominator is non-zero.
The pooled counts represent repeated held-out inference decisions rather than
independent unique patients.

Split-specific estimates are additionally summarized using their mean, standard
deviation and, where shown, empirical 2.5th--97.5th percentiles.
These quantities describe sensitivity to random partitioning and are not interpreted
as patient-level confidence intervals or as 500 independent statistical replicates.

Conditional metrics with zero denominators are reported as not estimable.
Threshold summaries are calculated only over partitions in which the corresponding
calibration problem is feasible; no artificial threshold is assigned to an infeasible
partition.
Calibration infeasibility is treated as an operational outcome and results in referral
rather than an accepted AI decision.

Comparator systems use identical random partitions and held-out records, so observed
differences reflect rejection and calibration strategy rather than changes in the test
population.
\(K_{\mathrm{meet}}\) is interpreted descriptively and not as a simultaneous
family-wise guarantee.
No null-hypothesis significance testing is used for the primary analyses; the formal
risk-control statements derive from the calibration procedure and the exchangeability
conditions in Supplementary Methods~\ref{sec:supp_validity}.

The reported 95\% patient-cluster bootstrap percentile intervals are the empirical 2.5th and 97.5th percentiles of 1,000 paired procedure replicates. For each replicate, a new patient-disjoint router-calibration, specialist-calibration and evaluation partition is formed within sources, and patients are then sampled with replacement within each source and role stratum. In the primary analysis, one genuine decision is selected per original patient in that replicate, and duplicate bootstrap copies carry the same selected decision. Router and specialist thresholds are recalibrated within every replicate, and Proposed LEC and routed specialist-only rejection use the same replicate for paired differences. Infeasible calibrations invoke reject-all and contribute zero acceptance for the affected gate; risk summaries omit zero-denominator replicates while coverage retains them.

These percentile intervals summarize the joint partitioning and patient-resampling variability of a recalibrated single-split procedure alongside the reference point estimates pooled over 500 partitions. They are not obtained by bootstrapping the 500-partition pooled estimator and should not be interpreted as 95\% confidence intervals for that estimator. Neither the 500 overlapping reference partitions nor the 1,000 resampling draws are independent patient cohorts. The upstream checkpoint and adapter-training workflow is distinct from this frozen-score calibration and evaluation procedure.

\subsection{Dataset access and source governance}
\label{sec:supp_access}
\begingroup\raggedright
The ten source collections and provider records used to define the frozen-inference manifests are listed below. The access and reuse conditions were checked against the provider records available on 3 November 2026. Access to and reuse of each source collection remain governed by its provider-specific terms; public availability is not interpreted as unrestricted permission to redistribute source files or identifiers.
\begin{description}
\raggedright
\item[LungHist700.] The public dataset is deposited on Figshare at \url{https://doi.org/10.6084/m9.figshare.25459174} under the Creative Commons Attribution 4.0 International licence, which requires attribution, a licence link and an indication of changes. The released patient-linking identifiers are used internally for grouping.
\item[BreakHis.] The dataset is described by Spanhol et al.~\citep{si-spanhol2016breakhis}. The official University of Paran\'a provider page is \url{https://web.inf.ufpr.br/vri/databases/breast-cancer-histopathological-database-breakhis/}. The provider permits non-commercial research use provided that the source publication is cited. The patient/slide component documented in the SOB filename hierarchy is used internally for grouping.
\item[COVID\_CT.] The source study and dataset description are available at \url{https://arxiv.org/abs/2003.13865}, with the associated repository linked from that record. The repository documentation states that the CT images were collected from published articles and that copyright remains with the respective authors and publishers. We therefore do not redistribute images, publication-derived filenames, article identifiers or source-level patient identifiers. COVID and non-COVID records are grouped only using the identifiers supplied with the source metadata.
\item[LDFC.] The dataset ``A Lung Nodule Dataset with Histopathology-based Cancer Type Annotation'' is deposited as version~1 at \url{https://doi.org/10.5281/zenodo.8422229} and as the DICOM version at \url{https://doi.org/10.5281/zenodo.11024613}; both records are open under CC BY 4.0. The accompanying code is at \url{https://github.com/chycxyzd/LDFC}; its software licence does not replace the data licence. Original class~0 is treated as benign and classes~1--2 as malignant, with nodules grouped by the patient component of the source filename.
\item[ImageCHD.] The source study at \url{https://arxiv.org/abs/2101.10799} describes the public release of 110 three-dimensional cardiac CT volumes. The study record does not state a standard data-redistribution licence; reuse therefore remains subject to the terms attached to the authors' distribution. Each volume is one decision with a 16-label congenital-heart-disease target.
\item[ChestX\_ray14.] The de-identified NIH Clinical Center release is available from \url{https://nihcc.app.box.com/v/ChestXray-NIHCC}; the original paper is at \url{https://arxiv.org/abs/1705.02315}. Use follows the NIH provider terms, including source citation and acknowledgement of the NIH Clinical Center. The released 14-label finding sets and supplied patient identifier are used for analysis and grouping.
\item[CBIS-DDSM.] The collection is hosted by The Cancer Imaging Archive at \url{https://www.cancerimagingarchive.net/collection/cbis-ddsm/}, with data DOI \url{https://doi.org/10.7937/K9/TCIA.2016.7O02S9CY}. Images and official case-description tables are CC BY 3.0; dataset citation and compliance with the TCIA Data Usage Policy and Restrictions are required (\url{https://www.cancerimagingarchive.net/data-usage-policies-and-restrictions/}). Cropped-lesion DICOM files are matched through the four official tables and supplied participant grouping; benign without callback is grouped with benign.
\item[BUS-BRA.] The anonymized public dataset is deposited on Zenodo at \url{https://doi.org/10.5281/zenodo.8231412}. The record specifies open access under CC BY 4.0, requires citation of the dataset paper and identifies PEB/COPPE-UFRJ as the principal distributor. The released benign/malignant labels and patient grouping are used.
\item[PU2756.] The public dataset is deposited on Figshare at \url{https://doi.org/10.6084/m9.figshare.32672274} under CC BY 4.0; the accompanying Scientific Data article is at \url{https://doi.org/10.1038/s41597-026-07715-0}. The task is biopsy-confirmed benign--malignant pulmonary-tumour classification, with one patient-scoped decision per released patient.
\item[ACDC.] The Automated Cardiac Diagnosis Challenge provider page is \url{https://www.creatis.insa-lyon.fr/Challenge/acdc/databases.html}. The provider describes the examinations as anonymized, makes the challenge data available for scientific use and requires citation of Bernard et al.~\citep{si-bernard2018acdc}. Further access remains governed by the provider's research-use conditions. The five diagnostic groups are NOR, MINF, DCM, HCM and RV.
\end{description}
\par\endgroup

\end{document}